\documentclass[10pt,twocolumn,letterpaper]{article}
\usepackage{stylerecall}
\usepackage[T1]{fontenc}
\usepackage{graphicx}
\usepackage{amsmath,amssymb}
\usepackage{booktabs}
\usepackage{stfloats}
\usepackage{placeins}
\usepackage{needspace}
\usepackage{tikz}
\usetikzlibrary{arrows.meta}

\input{glyphtounicode}
\definecolor{linkblue}{rgb}{0.21,0.49,0.74}
\usepackage[breaklinks,colorlinks,allcolors=linkblue]{hyperref}
\hypersetup{
  pdftitle={StyleRecall: Long-Term Appearance Consistency for Rendered Video Stylization},
  pdfauthor={Liangzhen Fei; Zhizhen Wu; Ganggui Ding; Yazhen Yuan; Juyong Zhang},
  pdfsubject={Long-term appearance consistency for rendered video stylization},
  pdfkeywords={video stylization, temporal consistency, visual memory, diffusion models}
}

\title{StyleRecall: Long-Term Appearance Consistency for Rendered Video Stylization}
\author{
  Liangzhen Fei\textsuperscript{1,2,*}\quad
  Zhizhen Wu\textsuperscript{3,4,*}\quad
  Ganggui Ding\textsuperscript{2,5}\quad
  Yazhen Yuan\textsuperscript{2,\dag,\ddag}\quad
  Juyong Zhang\textsuperscript{1,\dag}\\[3pt]
  {\small \textsuperscript{1}University of Science and Technology of China\quad
   \textsuperscript{2}Tencent}\\
  {\small \textsuperscript{3}Universit\"at Stuttgart\quad
   \textsuperscript{4}Max-Planck-Institute for Intelligent Systems}\\
  {\small \textsuperscript{5}Zhejiang University}\\[3pt]
  {\small \textsuperscript{*}Equal contribution.\quad
   \textsuperscript{\dag}Corresponding authors.\quad
   \textsuperscript{\ddag}Project lead.} \\
  {\small Project page\enspace\urlstyle{same}\url{https://flzcn.github.io/StyleRecall-site/}}
}

\makeatletter
\apptocmd{\@maketitle}{\vspace{-14pt}\begin{minipage}{\textwidth}
  \centering
  \vspace{-1em}
  \includegraphics[width=\linewidth]{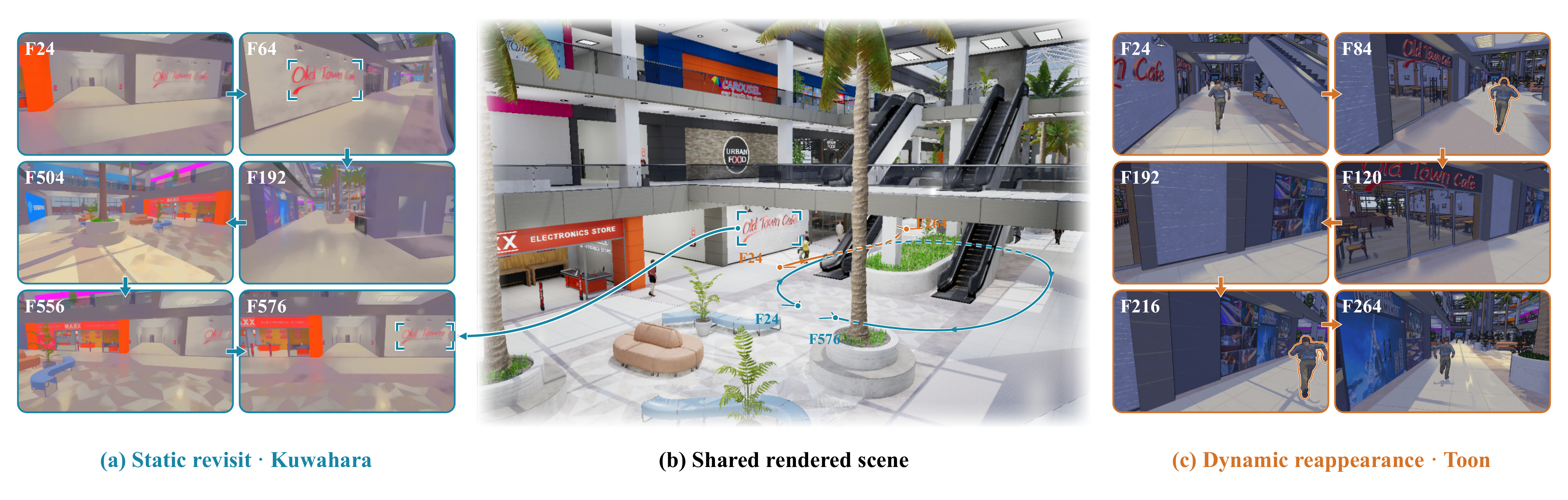}
  \vspace{-2em}
  \captionsetup{hypcap=false}
  \captionof{figure}{\textbf{Long-term revisit consistency in rendered video stylization.} Given a rendered video and a style condition, StyleRecall generates long stylized sequences while preserving the appearance established in earlier frames. It retrieves and reuses historical appearance when static surfaces are revisited or moving objects reappear after extended absence. Panels (a) and (c) illustrate these two cases within the shared rendered scene (b).}
  \label{fig:teaser}
\end{minipage}
\vspace{10pt}
}{}{}
\makeatother

\begin{document}
\maketitle
\raggedbottom
\begin{abstract}

Video stylization often assigns inconsistent colors and textures to content reappearing beyond the generator’s temporal context. Maintaining its appearance requires recovering details scattered across historical views while excluding unrelated content. We present \textbf{StyleRecall} for long-term appearance consistency in rendered video stylization. StyleRecall locates recurring content using source observations and retrieves its stylized appearance from earlier outputs. Scene-guided retrieval combines geometric correspondence for static surfaces with material-appearance matching for dynamic objects, complemented by image-guided retrieval from source RGB frames. Each branch selects complementary historical views and retains locally relevant patches. \textbf{Recall Fusion Attention (RFA)} integrates these appearance references across views to guide generation. Generated outputs become history, extending appearance reuse beyond the active temporal context. Experiments on static revisits and dynamic-object reappearances demonstrate improved consistency on seen and unseen styles. On unseen styles, StyleRecall improves Exact and Aligned Revisit PSNR over adapted TeleStyle by 13.3 and 5.0 dB, respectively. Compact patch references reduce DiT computation compared with complete historical frames.
\end{abstract}

\section{Introduction}
\label{sec:introduction}

Video stylization aims to change the appearance of a video while preserving its content and motion. It has been investigated with diffusion models for video translation, video editing, and video generation under textual or visual guidance~\cite{yang2023rerender,geyer2024tokenflow,li2026echostyle,jiang2025vace}.

A diffusion stylizer processes only a short clip at a time, because its context window holds a limited number of frames. Long videos are therefore processed window-by-window, where the only constraint is that the shared content between the windows is smooth. For long videos, however, there is also the need for \emph{long-term appearance consistency}. That is, content that reappears after the context window should retain its previous stylized appearance. As shown in Fig.~\ref{fig:teaser}, static surfaces that are revisited by the camera and moving objects that reappear after a long time should retain their previously established colors and textures.

Memory extends consistency beyond the context window. StreamV2V~\cite{liang2025streamv2v} reuses a bank of past features matched by similarity. Closing the Loop~\cite{ma2026closingloop}, GEAR~\cite{yang2026gear}, and COVRAG~\cite{joo2026covrag} retrieve historical frames/patches using camera poses and depth. MosaicMem~\cite{yu2026mosaicmem} and HyDRA~\cite{chen2026hydra} compose 3D-located patches or compressed memory tokens. Note that except for StreamV2V, the above methods generate videos along given camera trajectories.

Videos rendered from an explicit 3D scene contain scene information per frame. This is true for games, animation, and reconstructed scenes such as 3D Gaussian Splatting~\cite{kerbl2023gaussians}. Scene information such as depth, camera parameters, and Albedo~\cite{epic_postprocess} identifies the same surface across distant frames.

The first problem is that scene information locates recurring content, but its stylized appearance is only available in the previous outputs. This content is distributed across several earlier frames, each of which covers part of the content and also contains irrelevant content. Using complete frames would increase the computation. The second problem is that depth and camera parameters match only static surfaces, so moving objects need matching on Albedo or source frames.

Recent video stylizers and editors store their history in time order. TeleStyle~\cite{zhang2026telestyle}, our backbone, propagates the style of a stylized first frame. JoyAI-Video-Edit~\cite{xiao2026joyaivideoedit} attends to the first and most recent segments. SANA-Streaming~\cite{zhao2026sana} introduces a fixed-size recurrent state across the entire history. Distant content thus reaches the stylizer only via the first frame or a compressed state.

In this work, we present \emph{StyleRecall}, which retrieves the stylized appearance of recurring content from all previous outputs. This allows the recurring content to retain its established style. We use two branches to locate the content. The \emph{scene-guided branch} follows static surfaces using camera and depth, and moving objects using masked Albedo. The \emph{image-guided branch} compares the source RGB frames. Both branches rate local correspondence using \emph{Cue-wise Scoring}. Since each earlier frame covers only part of the content, each branch selects frames using \emph{Complementary Gain}. Then, \emph{ArgmaxFuse} assigns each current patch its best-scoring historical patch. Only these stylized patches are passed to the stylizer. Finally, \emph{Recall Fusion Attention} (RFA) merges these partial views. The current frames attend to both branches via RFA. We evaluate long-term appearance consistency, style and content fidelity, and cost on seen and unseen styles, a second backbone, and 3DGS scenes.

Our StyleRecall improves the long-term revisit consistency compared to TeleStyle (adapted) and the other compared baselines, including on styles that are not adapted. Compared to using the selected historical frames in full, we can reduce the DiT FLOPs by 43.5\% while retaining comparable aligned-revisit PSNR using compact patch references. Further, combining scene-guided and image-guided retrieval improves the consistency compared to using either branch alone, thereby justifying their complementary use.

Our contributions are as follows:
\begin{itemize}
    \item We propose scene- and image-guided recall of stylized history in one checkpoint, run jointly or alone, for long-term appearance consistency in rendered video stylization.
    \item We formulate selective historical retrieval using Complementary Gain and ArgmaxFuse, which only passes the matching historical patches to the stylizer.
    \item We design Recall Fusion Attention, which merges partial views across historical frames within each branch, while the current frames attend jointly to both branches.
\end{itemize}

\section{Related Work}
\label{sec:related}

\paragraph{Video stylization and editing.}
Rerender A Video~\cite{yang2023rerender} translates sparse keyframes under first-frame and optical-flow constraints and fills intermediate frames by patch-based propagation and blending. TokenFlow~\cite{geyer2024tokenflow} jointly edits keyframes and propagates their diffusion features through nearest-neighbor correspondences of the source video. TeleStyle~\cite{zhang2026telestyle}, our video backbone, stylizes the first frame from a reference image and propagates its style across the video. EchoStyle~\cite{li2026echostyle} stylizes from text prompts and extends to long videos by conditioning each segment on the previous segment's overlapping stylized frames. VACE~\cite{jiang2025vace} unifies reference-guided generation and video editing through a common conditioning interface. JoyAI-Video-Edit~\cite{xiao2026joyaivideoedit} edits streaming video from instructions and optional reference images and attends to the first and recent chunks. The temporal context of these methods ends at keyframes, a first frame, overlapping segments, or recent chunks. When surfaces reappear after long intervals, StyleRecall retrieves and fuses historical stylized patches located by rendering signals and source RGB.

\paragraph{Memory for long video generation.}
Chen et al.~\cite{chen2026past} distinguish four combinable memory carriers. As visual memory, WorldMem~\cite{xiao2025worldmem} retrieves latents by field-of-view overlap and time, Context as Memory~\cite{yu2025contextmemory} retrieves co-visible frames from the full history and concatenates them as context, and FramePack~\cite{zhang2025framepack} compresses history by importance into a bounded context. LongLive~\cite{yang2026longlive} keeps frame-sink KV states beside a rolling cache as implicit state memory. Spatia~\cite{zhao2026spatia} maintains an updated scene point cloud as explicit state memory. LaCT~\cite{zhang2026lact} compresses clean chunks into fast weights as adaptive parametric memory and queries them during subsequent denoising. VMem~\cite{li2025vmem} combines carriers, retrieving views through surfels visible from the target camera. In rendered video stylization, StyleRecall retrieves previously stylized frames through the source rendering buffers and RGB frames and reuses their established appearance.

\paragraph{Rendering and correspondence for video generation.}
GEN3C~\cite{ren2025gen3c} conditions synthesis on target-view renderings of a point-cloud cache updated from generated chunks. UCM~\cite{xu2026ucm} guides attention to retrieved historical frames by warping their positional encodings with depth and camera poses. Lyra 2.0~\cite{shen2026lyra} retrieves views by 3D overlap and guides attention with warped canonical coordinates. GEAR~\cite{yang2026gear} aggregates geometrically matched historical tokens for each target patch through an auxiliary correspondence-attention branch. These methods target camera-controlled video generation. StyleRecall stylizes an existing rendered sequence and recalls earlier stylized appearance of the same content using correspondences from scene information and source RGB.

\begin{figure*}[t]
\centering
\includegraphics[width=\textwidth]{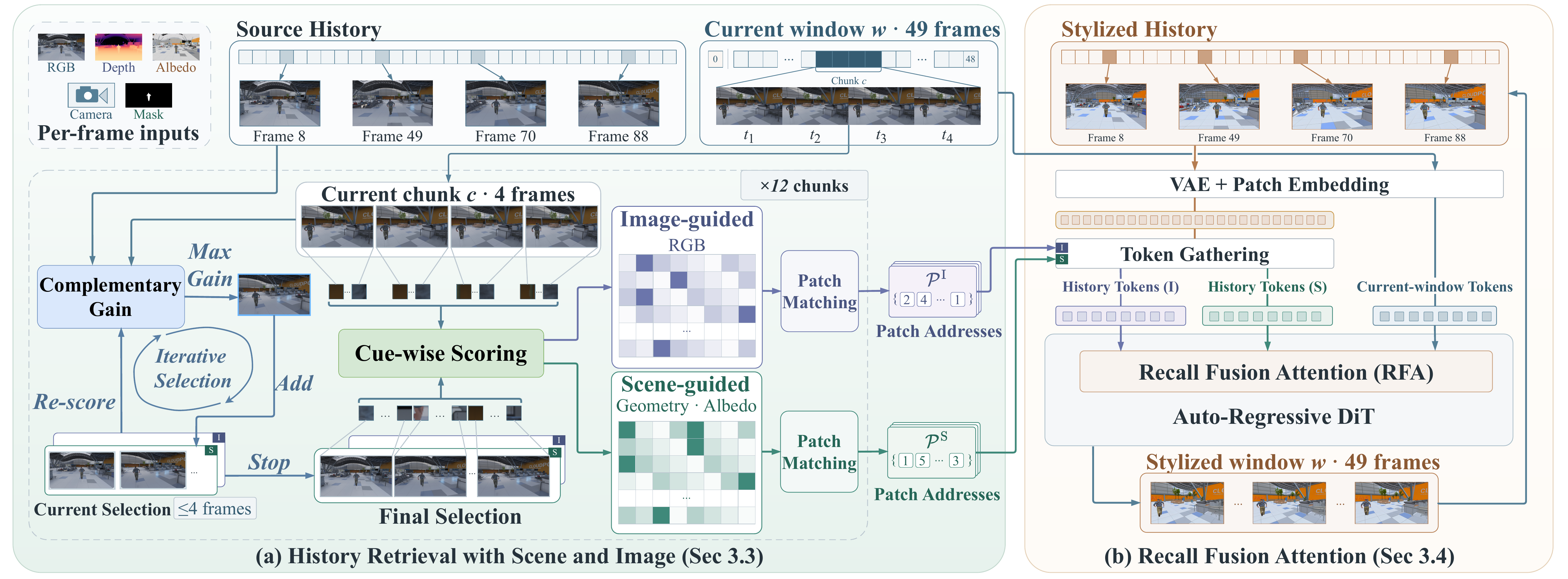}
\caption{\textbf{Overview of StyleRecall.} (a) History Retrieval with Scene and Image. The illustrated 49-frame window comprises one boundary frame and twelve four-frame chunks. The image-guided (I) branch matches source RGB, while the scene-guided (S) branch uses geometry for static content and Albedo for dynamic content. For each chunk, the branches independently select up to four historical frames by Complementary Gain and use Cue-wise Scoring and argmax patch matching to retain deduplicated patch addresses \(\mathcal P^{\mathrm I}\) and \(\mathcal P^{\mathrm S}\). (b) Recall Fusion Attention (RFA). These addresses gather appearance tokens from stylized historical frames after VAE encoding and patch embedding, using matching source-frame indices; all current-window tokens are retained. Within an autoregressive DiT, RFA integrates the retrieved stylized appearance with the current-window representation. Generated outputs provide stylized history for subsequent windows.}
\label{fig:method-overview-preview}
\vspace{-1mm}
\end{figure*}

\section{Method}
\label{sec:method}

\subsection{Problem Formulation}
\label{sec:task}
\label{sec:style-condition}
We aim to stylize a rendered source video so that recurring content keeps its established appearance, even after a long absence. The video has RGB frames $X_{0:T-1}$ of length $T$ and scene information $R_{0:T-1}$ from the rendering engine. Each $R_t$ contains depth $D_t$ and camera parameters. These quantities relate static content across frames. When available, $R_t$ also contains Albedo $A_t$ and a binary dynamic-object mask $M_t$ for dynamic content. Given a stylized version $Y_0^{\mathrm{cond}}$ of the first frame, we generate a stylized sequence $Y_{0:T-1}$. In temporal order, a video stylizer $\Psi_\theta$ generates current frames (subscript $\mathrm{cur}$) from historical frames generated earlier (subscript $\mathrm{hist}$):
\begin{equation}
\begin{aligned}
Y_{\mathrm{cur}}&=\Psi_\theta\bigl(X_{\mathrm{cur}},\,Y^{\mathrm{cond}},\,Y_{\mathrm{hist}}[\mathcal P]\bigr),\\
\mathcal P&=\operatorname{Recall}\bigl(X_{\mathrm{cur}},R_{\mathrm{cur}};\,X_{\mathrm{hist}},R_{\mathrm{hist}}\bigr),
\end{aligned}
\label{eq:task}
\end{equation}
where $Y^{\mathrm{cond}}$ is $Y_0^{\mathrm{cond}}$ at the first step and the last historical frame afterwards. The memory module $\operatorname{Recall}$ selects historical patch addresses $\mathcal P$ from source frames and scene information only. The stylizer obtains the stylized history at these addresses.

\subsection{Method Overview}
\label{sec:overview}
\label{sec:windows}
\label{sec:memory}
We realize Eq.~\eqref{eq:task} with an autoregressive DiT-based video stylizer and reuse the appearance of its earlier outputs (Fig.~\ref{fig:method-overview-preview}). $\operatorname{Recall}$ has two branches. The \emph{scene-guided branch} $\mathrm S$ uses geometry for static content and Albedo for dynamic content. The \emph{image-guided branch} $\mathrm I$ matches complete source RGB frames. Each branch measures local correspondence by \emph{Cue-wise Scoring}, selects frames by \emph{Complementary Gain}, and retains patch addresses by argmax matching (Sec.~\ref{sec:history-addressing}). The addresses of both branches form $\mathcal P$. RFA fuses the retrieved tokens across frames within each branch and chunk and lets current queries attend jointly to both history states, the current window, and the image condition (Sec.~\ref{sec:history-integration}).

\subsection{History Retrieval with Scene and Image}
\label{sec:history-addressing}

To retrieve history selectively, we process each current chunk in two stages, frame selection and patch matching. Each window $w$ of $L$ frames starts at a boundary frame, the previous window's last frame. Its other $L-1$ frames form chunks of $C$ frames, each one VAE latent time step. For one chunk (index omitted), $\Omega$ and $\mathcal P_{\mathrm{cur}}$ denote its pixel and patch observations, each with a source time and position. We write $p_{\mathrm{cur}}$ and $p_{\mathrm{hist}}$ for current and historical patches. Branch $b\in\{\mathrm S,\mathrm I\}$ independently searches all historical frames preceding the current window, $\mathcal T_w$, and retrieves
\begin{equation}
\mathcal P^b=\mathcal M^b\bigl(\mathcal P_{\mathrm{cur}},\mathcal S^b(\mathcal P_{\mathrm{cur}},\mathcal T_w)\bigr),
\label{eq:argmax-reference-set}
\end{equation}
where frame selection $\mathcal S^b$ chooses a set of at most $N_{\mathrm{sel}}$ frames, and patch matching $\mathcal M^b$ retains the matched patches $\mathcal P^b$ within them.

Cue-wise Scoring measures local correspondence using appearance features and geometric reprojection. A frozen DINOv3~\cite{simeoni2025dinov3} encoder extracts $16\times16$ patch features for both branches. Branch $\mathrm S$ encodes Albedo images masked to dynamic pixels, and branch $\mathrm I$ encodes complete source RGB images. A current patch scores a historical frame $i$ by its best match,
\begin{equation}
\begin{aligned}
\operatorname{sim}(p_{\mathrm{cur}},p_{\mathrm{hist}})&=\left\langle\phi(p_{\mathrm{cur}}),\phi(p_{\mathrm{hist}})\right\rangle,\\
s(p_{\mathrm{cur}},i)&=\max_{p_{\mathrm{hist}}\text{ in }i}\operatorname{sim}(p_{\mathrm{cur}},p_{\mathrm{hist}}),
\end{aligned}
\label{eq:feature-frame-support}
\end{equation}
where $\phi(p)$ is the L2-normalized feature of patch $p$ in the branch's input image, so $\operatorname{sim}$ is a cosine similarity. On Albedo features, branch $\mathrm S$ computes $\operatorname{sim}_{\mathrm{alb}}$ and $s_{\mathrm{alb}}$ over patches containing dynamic pixels. On RGB features, branch $\mathrm I$ computes $\operatorname{sim}_{\mathrm{rgb}}$ and $s_{\mathrm{rgb}}$ over all patches. We admit a historical frame for Albedo when its mean $s_{\mathrm{alb}}$ over the chunk reaches the threshold $\theta_{\mathrm{alb}}$, weighting each current patch by its dynamic pixel count $d(p_{\mathrm{cur}})$. Every frame provides RGB evidence.

Branch $\mathrm S$ adds geometric evidence for static content. It reprojects each current static pixel $x$ into historical frame $i$ with its depth and camera parameters. The indicator $\chi(x,i)\in\{0,1\}$ marks whether this reprojection passes the boundary, visibility, and consistency checks. Reprojection accounts for camera motion alone, so branch $\mathrm S$ matches dynamic pixels by Albedo. The geometric similarity $\operatorname{sim}_{\mathrm{geo}}(p_{\mathrm{cur}},p_{\mathrm{hist}})$ is the fraction of static pixels of $p_{\mathrm{cur}}$ with valid reprojections into $p_{\mathrm{hist}}$. For static scenes, including Gaussian scenes without Albedo, branch $\mathrm S$ uses geometry alone.

To avoid repeated support for the same current content, we score frame sets in frame selection. Branch $\mathrm S$ scores a candidate set $\mathcal F$ by
\begin{equation}
J^{\mathrm S}=\sum_{x}\max_{i\in\mathcal F}\chi(x,i)+\lambda\sum_{p}d(p)\max_{i\in\mathcal F_{\mathrm{alb}}}s_{\mathrm{alb}}(p,i),
\label{eq:group-support}
\end{equation}
where $\mathcal F_{\mathrm{alb}}\subseteq\mathcal F$ holds the admitted frames, $x$ ranges over $\Omega$, and $p$ ranges over $\mathcal P_{\mathrm{cur}}$. The first term counts each geometrically supported static pixel once, however many frames support it. The second term weights each Albedo match by $d(p)$, so both terms count pixels. Dynamic appearance support thus scales with its visible area. The weight $\lambda$ balances the two terms and applies only to branch $\mathrm S$.

Branch $\mathrm I$ scores a candidate set $\mathcal F$ by the mean best RGB match over the current patches,
\begin{equation}
J^{\mathrm I}(\mathcal F)=\frac{1}{|\mathcal P_{\mathrm{cur}}|}\sum_{p_{\mathrm{cur}}\in\mathcal P_{\mathrm{cur}}}\max_{i\in\mathcal F}s_{\mathrm{rgb}}(p_{\mathrm{cur}},i).
\label{eq:image-frame-support}
\end{equation}
Each branch greedily maximizes its objective $J^b$ over $\mathcal T_w$. We call the marginal improvement $\Delta^b(i\mid\mathcal F)=J^b(\mathcal F\cup\{i\})-J^b(\mathcal F)$ the Complementary Gain. The branch starts from the best single frame. It then adds the frame with the largest positive gain until it selects $N_{\mathrm{sel}}$ frames or no positive gain remains. This procedure is the frame selection $\mathcal S^b$ in Eq.~\eqref{eq:argmax-reference-set}.

Patch matching then applies Cue-wise Scoring within the selected frames. For each current patch $p_{\mathrm{cur}}$ and evidence type $e$, it retains the best historical patch,
\begin{equation}
p_{\mathrm{hist}}^{e}=\operatorname*{arg\,max}_{p_{\mathrm{hist}}}\operatorname{sim}_{e}(p_{\mathrm{cur}},p_{\mathrm{hist}}),
\label{eq:patch-matching}
\end{equation}
where $p_{\mathrm{hist}}$ ranges over the patches of the selected frames, and over the dynamic patches of admitted frames for $e=\mathrm{alb}$. Branch $\mathrm S$ uses $e=\mathrm{geo}$, adding $e=\mathrm{alb}$ for current patches with dynamic pixels, and branch $\mathrm I$ uses $e=\mathrm{rgb}$. Geometry contributes an address only with positive support. We match at each of the $C$ source times of the chunk, and the deduplicated addresses of each branch form $\mathcal P^b$. See the appendix (Secs.~\ref{supp:static-addressing} and~\ref{supp:dynamic-addressing}) for geometric validity tests, feature settings, and selection details.

\subsection{Recall Fusion Attention}
\label{sec:history-integration}

\begin{figure}[t]
\centering
\includegraphics[width=\columnwidth]{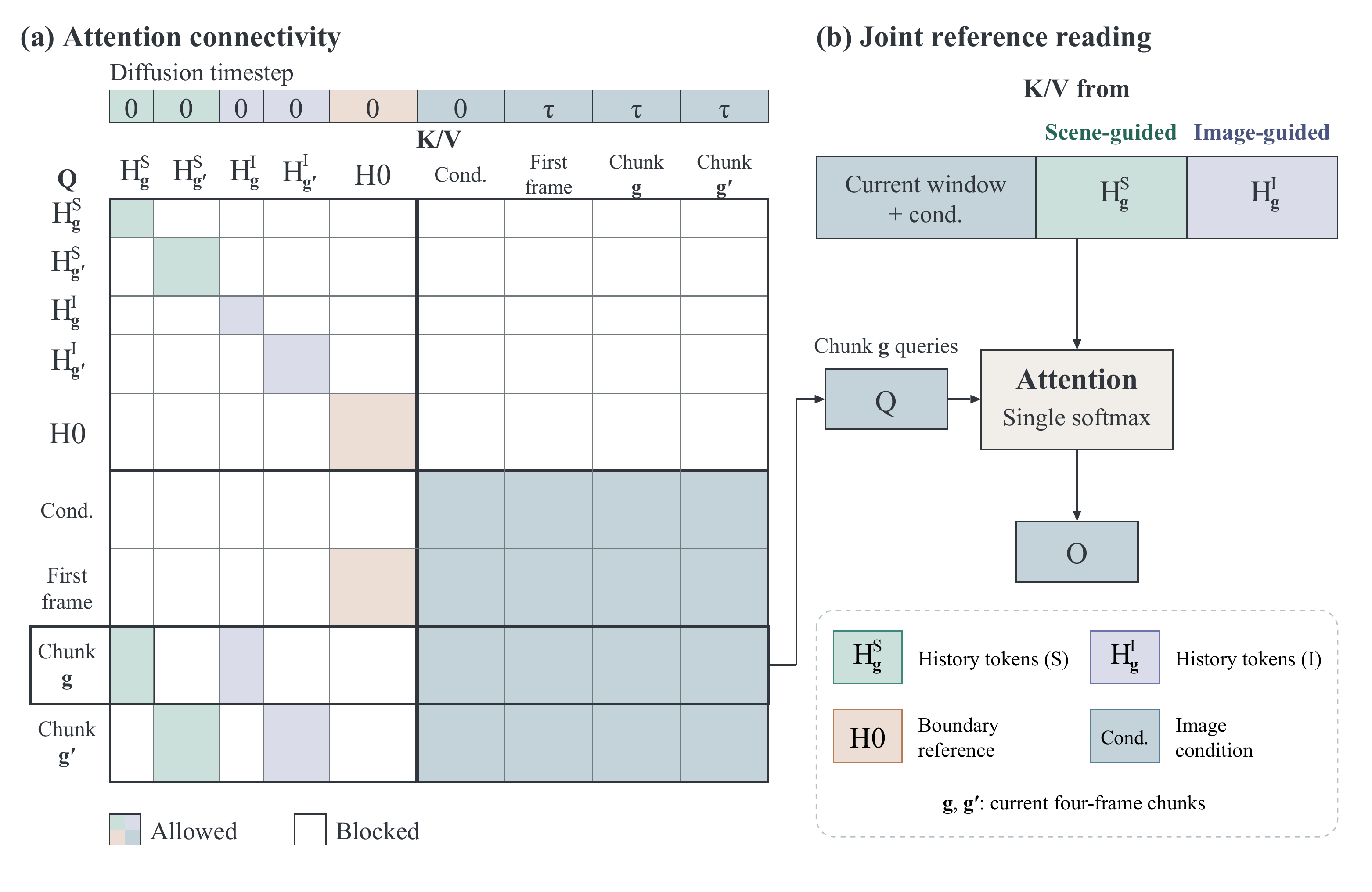}
\caption{\textbf{Recall Fusion Attention (RFA).} \textbf{(a)} Colored cells show allowed connections for representative chunks $g$ and $g'$; this pattern applies to all four-frame chunks. History self-attention spans source frames within each branch and chunk. \textbf{(b)} Current queries jointly read both history sets, current-window tokens, and the image condition through one softmax.}
\label{fig:attention-mask}
\end{figure}

To integrate the retrieved appearance references, we introduce \emph{Recall Fusion Attention} (RFA, Fig.~\ref{fig:attention-mask}). It combines history self-attention within each branch and current chunk with joint attention by the current queries. RFA performs the fusion step of \emph{ArgmaxFuse}, the per-branch pipeline of argmax patch matching, token gathering $\mathcal G$, and cross-frame fusion $\mathcal X$. ArgmaxFuse turns the retained addresses $\mathcal P^b$ of Eq.~\eqref{eq:argmax-reference-set} into the history state
\begin{equation}
H^b=\mathcal X\bigl(\mathcal G(\mathcal P^b)\bigr).
\label{eq:argmaxfuse}
\end{equation}

We gather the retained patches with $\mathcal G$ into the initial history state $H^{b,0}$. To keep context within the encoder's receptive field, we first encode the complete stylized image $Y_i^{\mathrm{mem}}$ of each historical frame $i$ with the frozen single-frame VAE $\mathcal E_{\mathrm{VAE}}$. The backbone's patch embedding then returns the token of each retained patch $p_{\mathrm{hist}}\in\mathcal P^b$ in frame $i$:
\begin{equation}
\mathcal G(\mathcal P^b)=\operatorname{PatchEmbed}\bigl(\mathcal E_{\mathrm{VAE}}(Y_i^{\mathrm{mem}}),\,p_{\mathrm{hist}}\bigr).
\label{eq:history-frame-encoding}
\end{equation}
Both branches and all chunks share this encoding.

We then turn the initial state into the history state by cross-frame fusion, $H^b=\mathcal X(H^{b,0})$. In each DiT block, RFA applies self-attention within each branch and current chunk, so retained tokens from different historical frames exchange information (Fig.~\ref{fig:attention-mask}(a)). History states remain separate across branches and chunks, even when they share an address. RFA updates these states with the backbone's attention and feed-forward layers.

RFA lets every query of the current chunk attend jointly to the noisy current-window tokens, the image condition $Y^{\mathrm{cond}}$, and both history states of that chunk (Fig.~\ref{fig:attention-mask}(b)). We compute the attention output $O$ for the current queries as
\begin{equation}
\begin{aligned}
O=\operatorname{Attn}\bigl(&Q,[K_{\mathrm{cur}};K^{\mathrm{cond}};K^{\mathrm S};K^{\mathrm I}],\\
&[V_{\mathrm{cur}};V^{\mathrm{cond}};V^{\mathrm S};V^{\mathrm I}]\bigr),
\end{aligned}
\label{eq:joint-memory-attention}
\end{equation}
where $Q$ holds the current queries, $(K_{\mathrm{cur}},V_{\mathrm{cur}})$ and $(K^{\mathrm{cond}},V^{\mathrm{cond}})$ are the keys and values of the current-window tokens and of $Y^{\mathrm{cond}}$, $(K^b,V^b)$ are those of branch $b$, and $[\cdot;\cdot]$ concatenates along the token dimension. We normalize all these keys with one softmax per query, so the stylizer learns how much each historical token contributes.

For RoPE~\cite{su2021roformer} in Eq.~\eqref{eq:joint-memory-attention}, we assign temporal positions to the selected historical frames of each branch in chronological order. We keep the original spatial coordinates of each retained token. The last selected frames of both branches share the position before the boundary reference H0 (Sec.~\ref{sec:oracle-boundary}), the image condition, and the current chunks. Further details on positional encoding and attention connectivity are provided in App. Sec.~\ref{supp:history-interface}.

\subsection{Training and Windowed Inference}
\label{sec:oracle-boundary}
To keep each window's first frame consistent with $Y^{\mathrm{cond}}$, we also encode $Y^{\mathrm{cond}}$ as a complete token grid, the boundary reference H0. Only the first-frame tokens attend to H0, and H0 stays outside both branches.

We train with both branches active in every example. Each branch retrieves from same-style ground-truth (GT) images at eligible past indices, without correspondence labels. We freeze the backbone and train only low-rank adapters (LoRA)~\cite{hu2021lora} in the Q/K/V/O projections, shared by the current and both history streams. The objective is the conditional flow-matching loss
\begin{equation}
\mathcal L_{\mathrm{FM}}=\mathbb E\left[\operatorname{MSE}\!\left(v_\theta(z_\tau,\tau;\mathcal C,H^{\mathrm{GT}}),\epsilon-z_0\right)\right],
\label{eq:flow-matching-loss}
\end{equation}
where $z_\tau$ interpolates the current target latent $z_0$ and Gaussian noise $\epsilon$ at timestep $\tau$. The condition $\mathcal C$ collects $X_{\mathrm{cur}}$, $Y^{\mathrm{cond}}$, and H0, while $H^{\mathrm{GT}}$ denotes the stylized GT history retrieved by both branches from eligible past frames.

At inference, one trained model runs in three modes, S+I with both branches and S-only or I-only with one branch. I-only uses the source RGB frames alone. A single-branch run retains RFA but omits the inactive branch's history state and its keys and values from Eq.~\eqref{eq:joint-memory-attention}. Each run uses its own outputs as history. We report them separately from reconstruction with GT history.

\section{Data Construction}
\label{sec:data-construction}
We construct a paired Unreal Engine dataset with controlled exact and displaced revisits and dynamic-object reappearances. Source videos are paired with Toon, Cel, and Kuwahara targets rendered under matched scene states. Geometric correspondences and visibility annotations support evaluation; surface identities and deformation data are excluded from retrieval. Capture, annotation, and split details can be found in the appendix (Sec.~\ref{supp:data-protocol}).

\section{Experiments}
\label{sec:experiments}
\renewcommand{\dblfloatpagefraction}{0.85}
\setcounter{dbltopnumber}{1}
\setcounter{dblbotnumber}{1}
\setlength{\dbltextfloatsep}{6pt plus 2pt minus 2pt}
\setlength{\dblfloatsep}{6pt plus 2pt minus 2pt}

\begin{table*}[!t]
\captionsetup{skip=6pt}
\caption{Comparisons on seen (a) and unseen (b) styles. S and I denote scene- and image-guided retrieval. The StyleRecall inference modes share one checkpoint; StyleRecall-VACE is trained separately. Scores are macro-averaged across sequences, scenes, and styles. Within each panel, the best and second-best scores are bold and underlined, respectively, based on unrounded values. IQ, MS, and AQ denote Imaging Quality, Motion Smoothness, and Aesthetic Quality.}
\label{tab:main-stylization}
\centering
\footnotesize
\renewcommand{\arraystretch}{1.0}
\setlength{\tabcolsep}{3pt}
\begin{tabular}{@{}l*{11}{c}@{}}
\toprule
& Style & Content & \multicolumn{3}{c}{Exact Revisit} & \multicolumn{3}{c}{Aligned Revisit} & \multicolumn{3}{c}{Video quality} \\
\cmidrule(lr){2-2}\cmidrule(lr){3-3}\cmidrule(lr){4-6}\cmidrule(lr){7-9}\cmidrule(l){10-12}
Method & CSD $\uparrow$ & DINO $\uparrow$ & PSNR $\uparrow$ & SSIM $\uparrow$ & LPIPS $\downarrow$ & PSNR $\uparrow$ & SSIM $\uparrow$ & LPIPS $\downarrow$ & IQ $\uparrow$ & MS $\uparrow$ & AQ $\uparrow$ \\
\midrule
\multicolumn{12}{@{}l}{\textit{(a) Comparison on seen styles: Toon, Cel, and Kuwahara}} \\
TeleStyle (adapted) & 0.787 & 0.720 & 21.00 & 0.739 & 0.239 & 21.77 & 0.864 & 0.129 & \underline{0.740} & \textbf{0.992} & 0.472 \\
StyleRecall (S-only) & 0.826 & 0.731 & 31.17 & 0.917 & 0.039 & 26.07 & 0.897 & 0.063 & 0.735 & 0.991 & 0.485 \\
StyleRecall (I-only) & \textbf{0.829} & \underline{0.734} & 32.90 & 0.934 & \underline{0.028} & \underline{26.84} & 0.900 & 0.059 & 0.730 & 0.991 & \underline{0.489} \\
StyleRecall (S+I) & \underline{0.828} & 0.731 & \textbf{33.83} & \underline{0.938} & \textbf{0.025} & \textbf{27.52} & \underline{0.905} & \textbf{0.053} & 0.721 & 0.991 & 0.484 \\
StyleRecall-VACE & 0.802 & \textbf{0.791} & \underline{33.26} & \textbf{0.954} & 0.029 & 26.83 & \textbf{0.916} & \underline{0.057} & \textbf{0.750} & \underline{0.991} & \textbf{0.512} \\

\midrule
\multicolumn{12}{@{}l}{\textit{(b) Comparison on unseen styles: Anime, Watercolor, and Flat Vector}} \\
TeleStyle & 0.629 & 0.477 & 12.30 & 0.445 & 0.513 & 11.31 & 0.477 & 0.421 & \underline{0.745} & 0.986 & 0.473 \\
TeleStyle (adapted) & 0.643 & 0.714 & 17.78 & 0.690 & 0.279 & 18.92 & 0.803 & 0.172 & 0.730 & \textbf{0.991} & 0.504 \\
VACE & 0.510 & \textbf{0.872} & 15.84 & 0.756 & 0.217 & 16.55 & 0.729 & 0.192 & 0.745 & 0.984 & \textbf{0.551} \\
JoyAI-Video-Edit & 0.599 & 0.647 & 21.26 & 0.767 & 0.167 & 16.76 & 0.668 & 0.183 & \textbf{0.774} & 0.976 & 0.525 \\
SANA-Streaming & 0.512 & 0.544 & 11.39 & 0.493 & 0.511 & 14.26 & 0.703 & 0.228 & 0.553 & 0.984 & 0.465 \\
EchoStyle & 0.479 & 0.413 & 12.82 & 0.603 & 0.481 & 13.67 & 0.669 & 0.289 & 0.516 & 0.987 & 0.447 \\
StyleRecall (S-only) & 0.713 & 0.720 & 28.31 & 0.905 & 0.048 & 22.68 & 0.842 & 0.088 & 0.711 & 0.989 & 0.532 \\
StyleRecall (I-only) & \underline{0.725} & 0.719 & 29.83 & 0.923 & 0.035 & 23.23 & 0.845 & 0.083 & 0.705 & 0.988 & 0.534 \\
StyleRecall (S+I) & \textbf{0.731} & 0.713 & \textbf{31.09} & \underline{0.932} & \textbf{0.027} & \textbf{23.93} & \underline{0.851} & \textbf{0.073} & 0.696 & 0.988 & 0.532 \\
StyleRecall-VACE & 0.673 & \underline{0.778} & \underline{30.46} & \textbf{0.951} & \underline{0.034} & \underline{23.74} & \textbf{0.884} & \underline{0.076} & 0.730 & \underline{0.989} & \underline{0.537} \\
\bottomrule
\end{tabular}
\end{table*}

\begin{figure*}[t]
\captionsetup{skip=6pt}
\centering
\includegraphics[width=0.90\textwidth]{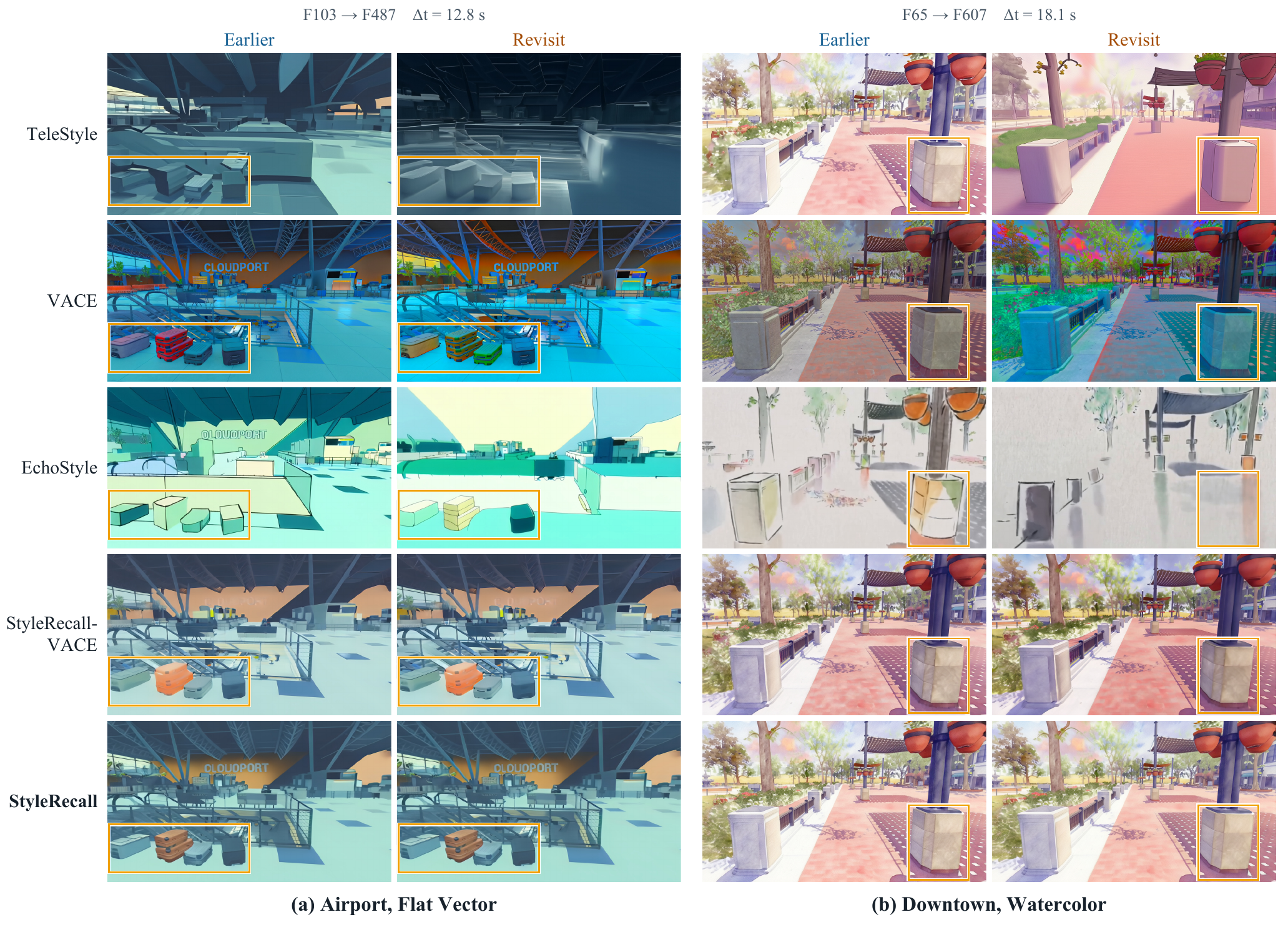}
\caption{\textbf{Exact revisits on unseen styles.} Each row pairs a method's earlier and revisit outputs under matched camera and scene states. Boxes highlight luggage (a) and a lamp base (b). Both StyleRecall variants use S+I.}
\label{fig:exact-revisit}
\end{figure*}

\begin{table}[t]
\captionsetup{skip=5pt}
\caption{\textbf{History ablation.} Aligned-revisit consistency and DiT costs on the same test subset. FLOPs and time are per-window means; memory is the maximum peak allocation.}
\label{tab:memory-ablation}
\centering
\footnotesize
\renewcommand{\arraystretch}{1.0}
\setlength{\tabcolsep}{1.5pt}
\begin{tabular*}{\columnwidth}{@{\extracolsep{\fill}}l*{6}{r}@{}}
\toprule
& \multicolumn{3}{c}{Aligned Revisit} & \multicolumn{3}{c}{DiT cost} \\
\cmidrule(lr){2-4}\cmidrule(l){5-7}
Configuration & \shortstack{PSNR\\(dB)\,$\uparrow$} & \shortstack{SSIM\\$\uparrow$} & \shortstack{LPIPS\\$\downarrow$} & \shortstack{FLOPs\\(T)\,$\downarrow$} & \shortstack{Time\\(s)\,$\downarrow$} & \shortstack{Mem.\\(GiB)\,$\downarrow$} \\
\midrule
Full48 (S+I) & \textbf{23.69} & \textbf{0.916} & \textbf{0.057} & 129,037.3 & 405.57 & 15.81 \\
Full4 (S+I) & 23.53 & 0.911 & \textbf{0.057} & 25,943.7 & 115.67 & 15.79 \\
StyleRecall (S+I) & 23.59 & 0.901 & 0.063 & 14,669.0 & 77.72 & 15.49 \\
\midrule
StyleRecall (S-only) & 23.01 & 0.887 & 0.071 & 9,895.2 & 53.89 & 9.60 \\
StyleRecall (I-only) & 22.83 & 0.889 & 0.074 & 10,807.3 & 57.63 & 9.86 \\
No history & 21.01 & 0.871 & 0.104 & \textbf{5,612.3} & \textbf{20.15} & \textbf{4.16} \\
\bottomrule
\end{tabular*}
\end{table}

\begin{figure*}[t]
\captionsetup{skip=3pt}
\centering
\includegraphics[width=\textwidth]{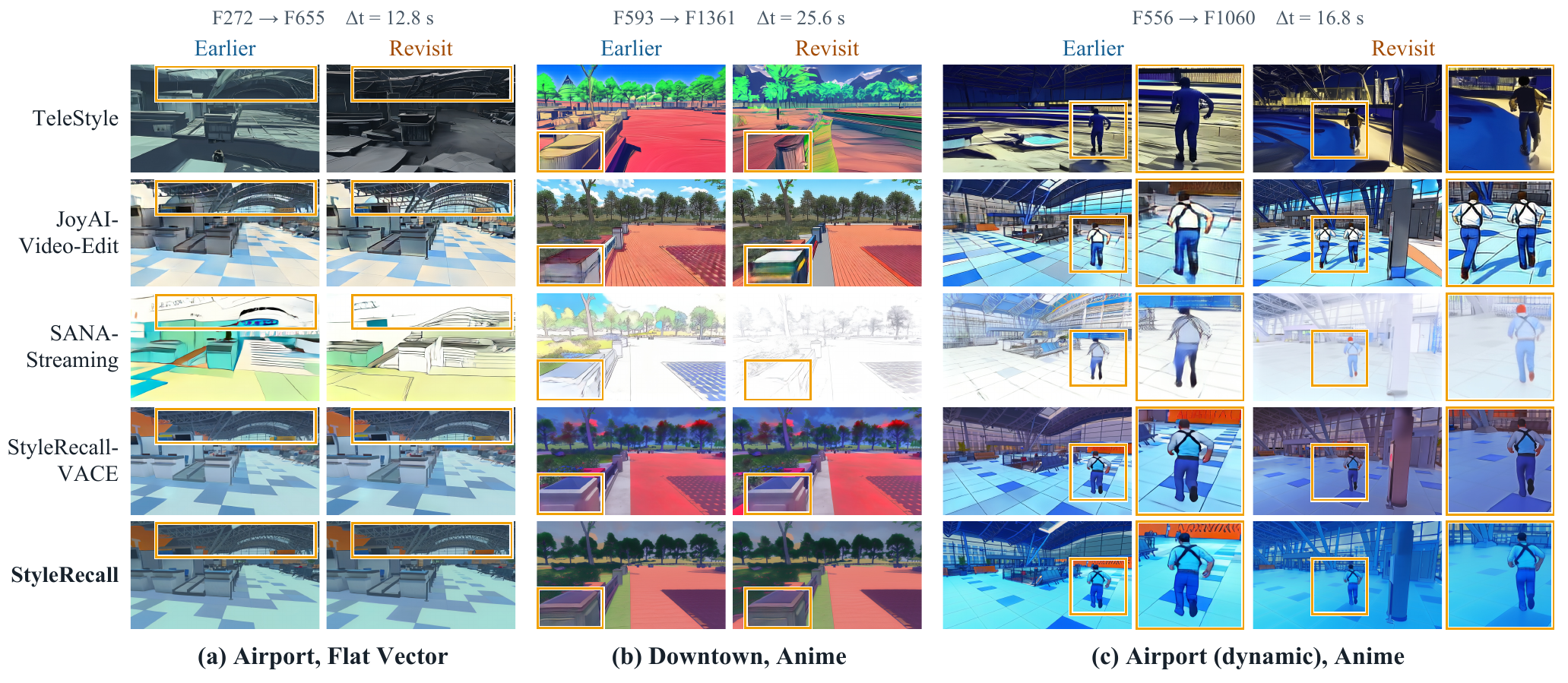}
\caption{\textbf{Aligned revisits on unseen styles.} Each row pairs a method's earlier and revisit outputs for static scenes (a,b) or character reentry (c). Images retain their original viewpoints, with dynamic details enlarged. Both StyleRecall variants use S+I.}
\label{fig:aligned-revisit}
\end{figure*}

\begin{figure*}[!t]
\captionsetup{skip=3pt}
\centering
\includegraphics[width=0.90\textwidth]{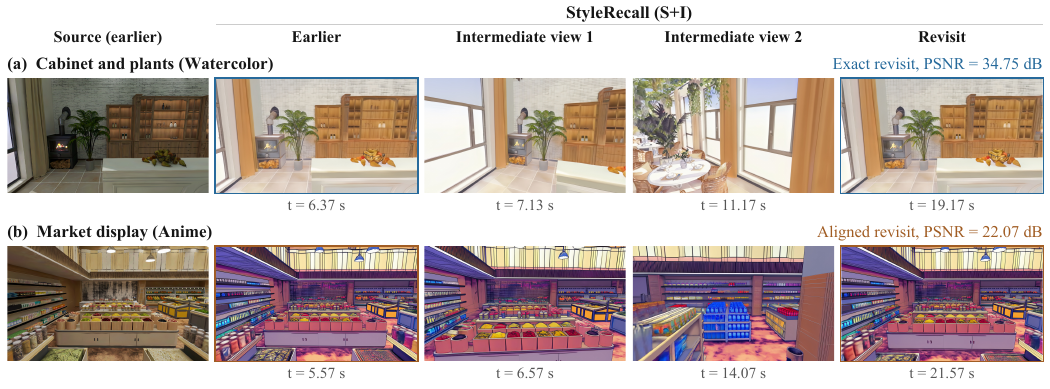}
\caption{\textbf{Application to reconstructed 3DGS scenes.} Outlines identify the Exact (a) and Aligned (b) revisit pairs. PSNR compares the generated outputs within each pair. Aligned evaluation uses reliable mesh correspondences without mask erosion.}
\label{fig:3dgs-application}
\end{figure*}

\subsection{Experimental Setup}
\label{sec:experimental-provenance}
\paragraph{Data and styles.}
Our training and validation data comprise 52 sequences from four UE scenes. We evaluate five static and three dynamic sequences of 433--1,537 frames from Airport and DownTown, with no captured frames shared between training and testing. Airport provides new trajectories in a training scene; DownTown is held out. Seen styles are Toon, Cel, and Kuwahara; unseen styles are Anime, Watercolor, and Flat Vector, which are excluded from adaptation.

\paragraph{Implementation.}
StyleRecall adapts TeleStyle's Wan2.1-T2V-1.3B backbone with LoRA while freezing the base weights. We evaluate it after 4,000 updates. StyleRecall-VACE is trained separately from Wan2.1-VACE-14B for 2,000 updates; the two backbones therefore use different initializations and training budgets. TeleStyle-based inference uses 25 UniPC steps without additional classifier-free guidance. We process 49-frame windows with stride 48 and four-frame chunks at $960\times544$ and 30 fps. Retrieval uses DINOv3 ViT-L/16, with at most $N_{\mathrm{sel}}=4$ frames per branch and $\theta_{\mathrm{alb}}=0.70$; $\lambda=2$ was chosen on the development set. Training uses stylized GT history, whereas inference uses the model's own earlier outputs. Further implementation details appear in App. Sec.~\ref{supp:experimental-protocol}.

\paragraph{Conditioning and evaluation.}
For seen styles, the initial image condition is paired stylized GT. For unseen styles, it is a fixed output of TeleStyle's image model given source frame~0 and a style reference. Methods supporting image conditioning share these conditions; SANA-Streaming and EchoStyle instead use source videos and text prompts through their native interfaces.

We report CSD~\cite{somepalli2024measuring} for style similarity to the fixed stylized first-frame reference, excluding frame~0; DINO~\cite{oquab2024dinov2,li2026dreamstyle} for source-content similarity; and the VBench~\cite{huang2024vbench} metrics Imaging Quality (IQ), Motion Smoothness (MS), and Aesthetic Quality (AQ). Revisit PSNR, SSIM, and LPIPS~\cite{zhang2018lpips} compare each method's output with its own earlier output. Exact Revisit uses matched camera and scene states; Aligned Revisit aligns visible regions using source-derived correspondences, including object motion. Evaluation pairs and correspondences are fixed independently of retrieval. We average sequence scores within each scene, then average scenes and styles equally. Full evaluation protocols appear in App. Sec.~\ref{supp:evaluation-details}.

\subsection{Comparison on Long Video Stylization}
\label{sec:main-comparisons}
We compare with TeleStyle~\cite{zhang2026telestyle}, VACE~\cite{jiang2025vace}, JoyAI-Video-Edit~\cite{xiao2026joyaivideoedit}, SANA-Streaming~\cite{zhao2026sana}, and EchoStyle~\cite{li2026echostyle}. TeleStyle (adapted) controls for data adaptation using the same training styles and a comparable training budget, without long-term history retrieval.

\paragraph{Quantitative results.}
Table~\ref{tab:main-stylization} supports the benefit of historical appearance references beyond data adaptation. Compared with TeleStyle (adapted), StyleRecall (S+I) improves Exact and Aligned Revisit PSNR by 13.32 and 5.01\,dB on unseen styles, respectively, with higher SSIM and lower LPIPS in both style groups. The benefit therefore extends to styles excluded from adaptation. SANA-Streaming and EchoStyle achieve high motion smoothness but substantially lower revisit consistency, showing that locally smooth motion does not ensure that previously observed surfaces and objects retain their appearance across distant revisits.

Strong revisit consistency with StyleRecall-VACE further supports applicability to a second video backbone, although comparison with original VACE combines the effects of adaptation and memory. StyleRecall (S+I) also improves CSD and AQ over TeleStyle (adapted), while its lower IQ indicates that consistency gains do not imply uniform improvements across quality metrics.

\paragraph{Qualitative results.}
StyleRecall better preserves earlier colors and shading under exact revisits (Fig.~\ref{fig:exact-revisit}), as well as surface details and character clothing under viewpoint changes and reentry (Fig.~\ref{fig:aligned-revisit}). Together, these examples support retention of previously established appearance for both static surfaces and moving objects, despite changes in viewpoint and visibility.

\subsection{Ablation Studies and Efficiency}
\label{sec:contribution-ablations}
\label{sec:resource-evaluation}
Table~\ref{tab:memory-ablation} compares history configurations on the same subset of the test set. Full48 supplies 48 complete historical frames to every current chunk, whereas Full4 supplies up to four selected frames per branch. StyleRecall uses the same selections as Full4 but retains compact patch sets through ArgmaxFuse. These three configurations are trained separately. S-only and I-only reuse the jointly trained StyleRecall checkpoint. No history disables all historical inputs, including H0, while retaining the fine-tuned weights.

\paragraph{Consistency and efficiency.}
StyleRecall (S+I) improves all three Aligned Revisit metrics over No history, gaining 2.58\,dB in PSNR. It achieves comparable PSNR to Full4 and Full48, with some trade-off in SSIM and LPIPS. Relative to these baselines, it reduces DiT FLOPs by 43.5\% and 88.6\% and achieves $1.49\times$ and $5.22\times$ speedups, respectively. These results demonstrate that selective historical processing preserves strong revisit consistency at substantially lower denoising cost.

\paragraph{Inference modes.}
Combining scene-guided and image-guided history improves revisit consistency over either branch alone, suggesting that the two retrieval routes provide complementary historical information. Both single-branch modes improve over No history while costing less than S+I. All three modes share the same checkpoint and require no retraining.

\subsection{Application}
\label{sec:rendered-input-generalization}
We apply the UE-trained TeleStyle-based model to reconstructed 3DGS scenes without further adaptation. For these static scenes, scene-guided retrieval uses camera parameters and rendered depth, while image-guided retrieval uses source RGB. Figure~\ref{fig:3dgs-application} shows that characteristic stylized appearances are retained across Exact and Aligned revisits in unseen styles, despite intervening camera motion. These examples demonstrate that historical appearance reuse is applicable to static reconstructed environments using their rendered observations, extending the framework beyond UE-authored scenes.

\section{Limitations}
\label{sec:limitations}
StyleRecall relies on reliable historical observations. Inaccurate camera or depth information and ambiguous material or RGB matches can introduce unsuitable references. Errors in generated history may propagate across windows, as accumulated drift is not explicitly corrected. Correctly retrieved references may therefore still contain artifacts from earlier generation.

ArgmaxFuse reduces the historical tokens processed by the DiT, but stored frames and retrieval candidates grow with sequence length, limiting storage and search scalability. Our reported resource savings concern DiT processing; end-to-end inference additionally includes retrieval and historical appearance encoding.

\section{Conclusion}
\label{sec:conclusion}
We presented StyleRecall for long-term appearance consistency in rendered video stylization. By linking geometric and appearance cues in the source sequence to relevant regions of previously stylized frames, the framework enables the generator to reuse established appearance when content reappears. Experiments demonstrate improved consistency across distant revisits on seen and unseen styles. Results with TeleStyle and VACE support the framework's applicability to different video backbones, while applications to reconstructed 3DGS scenes demonstrate its use beyond UE-rendered environments. Retaining compact historical references also reduces denoising computation relative to using complete historical frames. These findings show how selective retrieval and fusion of historical appearance can extend consistency beyond the generator's active temporal context.

\FloatBarrier

{\small
\bibliographystyle{ieeenat_fullname}
\bibliography{main}
}

\clearpage
\appendix
\newcommand{\mainref}[1]{\ref{#1}}
\newcommand{\maineqref}[1]{\eqref{#1}}
\newcommand{\maincite}[1]{\cite{#1}}
\twocolumn[{
  \centering
  \phantomsection
  \pdfbookmark[0]{Appendix}{appendix-overview}
  {\Large\bfseries Appendix\par}
  \vspace{0.7em}
  \begin{minipage}{\textwidth}
  \small\noindent
  This appendix details temporal memory organization (Sec.~\ref{supp:temporal-memory}),
  geometric and appearance retrieval (Secs.~\ref{supp:static-addressing}--\ref{supp:dynamic-addressing}),
  positional encoding and attention connectivity (Sec.~\ref{supp:history-interface}),
  data and experimental protocols (Sec.~\ref{supp:data-protocol}), and additional
  qualitative results and failure cases (Sec.~\ref{supp:additional-results}).
  Equation, figure, table, and citation numbers continue those of the main paper.
  \end{minipage}
  \vspace{0.9em}
}]
\section{\texorpdfstring{Temporal Organization and\\Memory Representation}{Temporal Organization and Memory Representation}}
\label{supp:temporal-memory}
\label{supp:notation}

We index generation windows by $w$, latent-time chunks by $g$, and the scene- and image-guided branches by $b\in\{\mathrm S,\mathrm I\}$, respectively.

\subsection{Source Times and Eligible History}
\label{supp:temporal-addressing}
Window $w$ covers source frames $48w$ through $48w+48$. Its first latent time step corresponds to the boundary frame $48w$. For retrieval, each subsequent latent step $g=1,\ldots,12$ draws its queries from four source frames,
\begin{equation}
\mathcal I_g=\{48w+4g-3,\ldots,48w+4g\}.
\label{eq:four-phase-mapping}
\end{equation}
At image resolution $N_H\times N_W=544\times960$, each frame has a $34\times60$ grid $\mathcal K$ of $16\times16$ patches. The four source times give the patch observations $\mathcal P_{\mathrm{cur}}(g)=\mathcal I_g\times\mathcal K$ and pixel observations $\Omega_g$. Patches at the same grid position in different frames are distinct queries. Both branches search every completed frame preceding the window,
\begin{equation}
\mathcal T_w=\{i\in\mathbb Z:0\le i<48w\}.
\label{eq:history-eligibility}
\end{equation}
For branch $b$, let $\mathcal F_g^b\subseteq\mathcal T_w$ be its selected frames and $\mathcal P_g^b$ its retained patch addresses. The first window has no ordinary history. The boundary image enters through H0 (Sec.~\ref{supp:boundary-variants}).

\subsection{Full-Frame Encoding and Retained Tokens}
\label{supp:implementation-shapes}
The frozen VAE encodes complete history frames before token gathering (Eq.~\maineqref{eq:history-frame-encoding}). At $544\times960$ resolution, the current 49-frame latent has shape $16\times13\times68\times120$ (channels, time, height, width); a history latent has shape $16\times1\times68\times120$. Each $16\times16$ image patch maps to a $2\times2$ latent patch and one DiT token, giving $2{,}040$ tokens per frame and the per-branch, per-chunk bound
\begin{equation}
0\le |\mathcal P_g^b|\le|\mathcal F_g^b|\,|\mathcal K|\le8{,}160.
\label{eq:reference-token-bound}
\end{equation}

\subsection{Independent History States}
\label{supp:memory-states}
Frozen encodings can be shared across branches and chunks, but each pair $(b,g)$ maintains its own DiT state because its attention context differs. The number of ordinary history tokens is
\begin{equation}
n_{\mathrm{hist}}=\sum_{g=1}^{12}
\bigl(|\mathcal P_g^{\mathrm S}|+|\mathcal P_g^{\mathrm I}|\bigr).
\label{eq:history-state-count}
\end{equation}
Empty sets add no keys or values; single-branch inference updates only the active branch's ordinary states.

\Needspace{8\baselineskip}
\section{Geometric Support}
\label{supp:static-addressing}

We specify geometric support for the scene-guided branch.

\subsection{Projection and Visibility Checks}
\label{supp:geometric-support}
For a static pixel observation $x$ at index $(u,v)$, we unproject its center $(u+0.5,v+0.5)$ using the current optical-axis depth and camera calibration. We project the resulting world point $P$ into historical frame $i$, obtaining expected depth $z_i^{\mathrm{cam}}$ and image coordinates. Subtracting $0.5$ from each coordinate gives the indices for bilinear sampling. The projection must lie in front of the camera. Its four interpolation neighbors must lie inside the image and have valid depths. All depths and camera translations are expressed in centimeters (converting metric 3DGS scenes to centimeters). A valid depth sample $D_t(x)$ at source frame $t$ is finite and satisfies
\begin{equation}
0<D_t(x)<D_{\max},
\label{eq:depth-validity}
\end{equation}
where $D_{\max}$ excludes far-plane and invalid background depths.

Let $\widetilde D_i$ denote the interpolated historical depth and $\widetilde P_i$ its unprojection. Using historical focal lengths $f_x,f_y$ in pixels and distances in centimeters, we compute
\begin{equation}
\begin{aligned}
\tau_z&=\max(2,\,0.01z_i^{\mathrm{cam}}),\\
\tau_X&=\operatorname{clip}\!\left(
\frac{2\sqrt{2}\,z_i^{\mathrm{cam}}}{\min(f_x,f_y)},\,2,\,20\right),\\
\delta(x,i)&=\max\!\left(
\frac{|z_i^{\mathrm{cam}}-\widetilde D_i|}{\tau_z},
\frac{\|P-\widetilde P_i\|_2}{\tau_X}\right).
\end{aligned}
\label{eq:normalized-residual}
\end{equation}
Geometric support $\chi(x,i)$ equals one for a static pixel with valid current depth, a valid projection, and $\delta(x,i)\le0.25$. It equals zero otherwise. Where dynamic objects are present, the supplied mask identifies their visible pixels, including when they are momentarily stationary.

\subsection{From Pixels to Frame Coverage}
\label{supp:selection-details}
Coverage is the union of valid pixel observations across selected history frames, with the four current source times counted separately (Eq.~\maineqref{eq:group-support}). In implementation, dividing both terms of $J^{\mathrm S}$ by $4N_HN_W$ preserves their relative weights and candidate ranking.

\subsection{From Pixels to a Patch Address}
\label{supp:argmax-geometry}
Within a selected frame, each valid reprojection votes for the historical grid cell containing its projected center. Let $\Omega_{\mathrm{stat}}(p_{\mathrm{cur}})$ be the static pixels of a current patch and $\mathcal V(p_{\mathrm{cur}},p_{\mathrm{hist}})$ the subset with valid reprojections into a particular historical patch. Its score is
\begin{equation}
\operatorname{sim}_{\mathrm{geo}}(p_{\mathrm{cur}},p_{\mathrm{hist}})
=\frac{|\mathcal V(p_{\mathrm{cur}},p_{\mathrm{hist}})|}
{|\Omega_{\mathrm{stat}}(p_{\mathrm{cur}})|}.
\label{eq:argmax-geometric-support}
\end{equation}
The denominator includes every static pixel of the query, including those whose projection failed. An empty static region or a maximum of zero yields no geometric address.

\section{Appearance Evidence and Complementary Selection}
\label{supp:dynamic-addressing}

\subsection{Cue-wise Scoring}
\label{supp:dynamic-features}
\begin{figure*}[!tbp]
\centering
\includegraphics[width=0.78\textwidth]{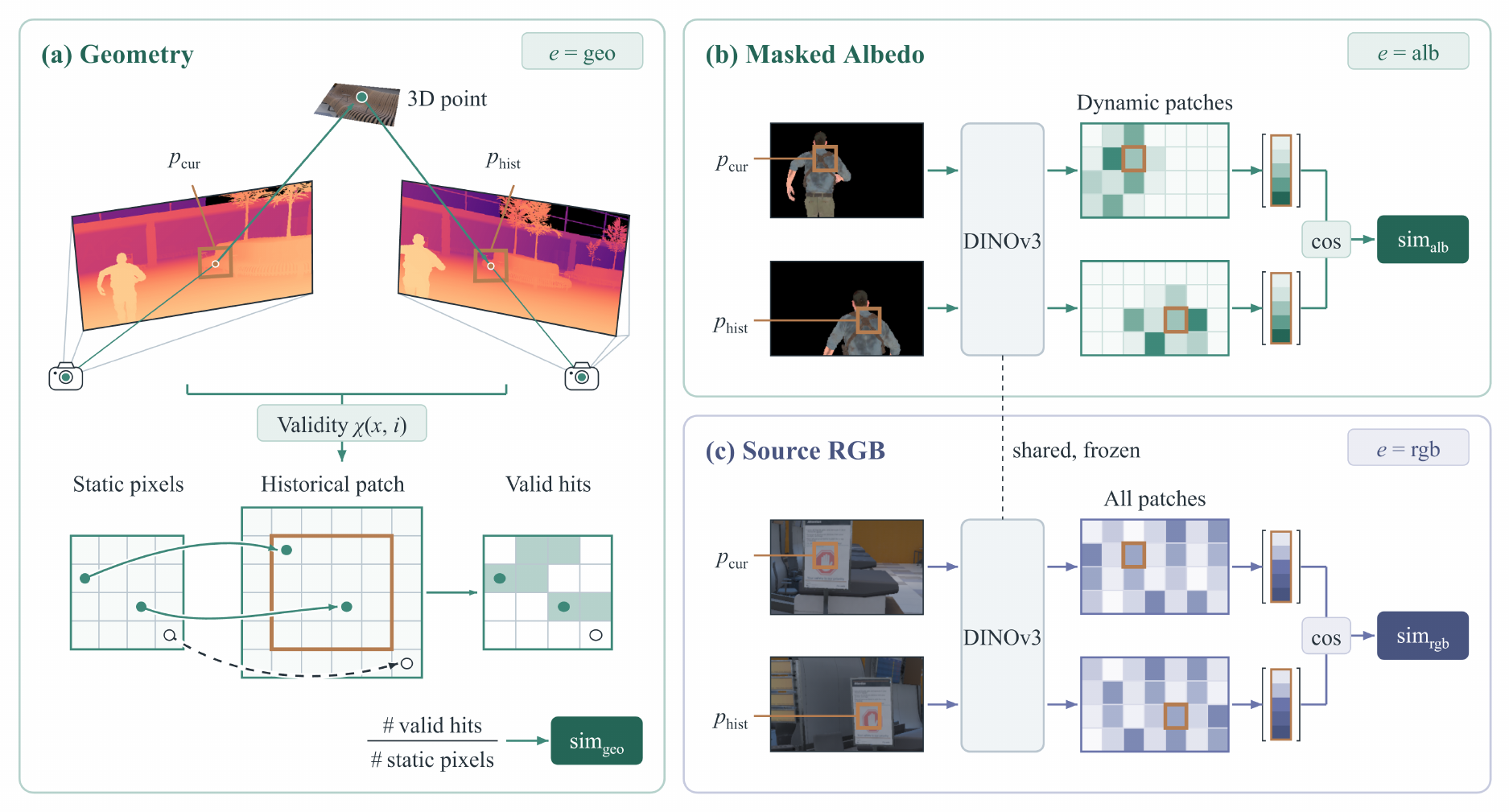}
\caption{\textbf{Cue-wise Scoring.} Geometry measures the fraction of a current patch's static pixels with valid reprojections into a candidate patch. The same pixel-level validity indicators $\chi$ also contribute to frame coverage. Masked Albedo and source RGB use the same frozen feature encoder to score dynamic and full-image patches, respectively.}
\label{fig:supp-cuewise}
\end{figure*}

Figure~\ref{fig:supp-cuewise} shows the evidence supplied by each cue for a current and historical patch. For Albedo we multiply each image by its binary dynamic-object mask before normalization. If $d(p)$ is the number of original dynamic pixels in patch $p$, Albedo queries have $d(p)>0$ and candidate patches in historical frame $i$ form
\begin{equation}
\mathcal D_{\mathrm{alb}}(i)=
\{p_{\mathrm{hist}}\text{ in }i:d(p_{\mathrm{hist}})>0\}.
\label{eq:dynamic-candidates}
\end{equation}
The RGB cue uses complete source RGB images and all patch locations. For each appearance cue, a frozen DINOv3 ViT-L/16~\maincite{simeoni2025dinov3} processes the full image after ImageNet normalization. We concatenate the 1,024-dimensional outputs of blocks 11 and 17 (indexed from zero) and L2-normalize each patch vector. Equation~\maineqref{eq:feature-frame-support} takes each current patch's largest cosine similarity in a candidate frame.

\subsection{When Albedo Contributes}
\label{supp:feature-support}
A historical frame contributes Albedo evidence only if it sufficiently matches the chunk's dynamic region. Let $n_g=\sum_{p\in\mathcal P_{\mathrm{cur}}(g)}d(p)$. For $n_g>0$ and nonempty $\mathcal D_{\mathrm{alb}}(i)$, the admission score is
\begin{equation}
\overline s_{\mathrm{alb}}(i)=
\frac{\sum_{p:\,d(p)>0}d(p)\,s_{\mathrm{alb}}(p,i)}{n_g},
\label{eq:albedo-admission}
\end{equation}
where $p$ ranges over the four source times. Under admission threshold $\theta_{\mathrm{alb}}=0.70$, the eligible frames for this cue are
\begin{equation}
\mathcal T_{\mathrm{alb}}(g)=
\{i\in\mathcal T_w:\mathcal D_{\mathrm{alb}}(i)\ne\varnothing,\
\overline s_{\mathrm{alb}}(i)\ge0.70\}.
\label{eq:albedo-eligible}
\end{equation}
When $n_g=0$, this set is empty. Every historical frame remains eligible for geometry. An admitted frame can contribute both geometry and Albedo to $J^{\mathrm S}$. We selected $\lambda=2$ by comparing multiple values on the development set. It weights Albedo relative to geometry only during scene-guided frame selection; S/I fusion weights are determined by attention. RGB uses the full historical pool.

\subsection{Complementary Gain}
\label{supp:dynamic-selection}
Algorithm~\ref{alg:history-chunk-retrieval} implements Complementary Gain. The image-guided branch accepts its best first frame whenever history is available, whereas the scene-guided branch requires positive evidence. The first RGB selection initializes its per-patch support with raw cosine scores. Albedo contributes zero until the first admitted frame, whose raw scores initialize its support. Subsequent gains measure new geometric coverage and improvements over initialized appearance scores.

\subsection{Constructing the Reference Sets}
\label{supp:argmax-appearance}
Frame selection pools evidence over the four source times; patch matching then searches only the selected frames. $\text{\textsc{Match}}_e$ returns the best eligible address as a singleton, or $\varnothing$ (Eq.~\maineqref{eq:patch-matching}), under the cue-specific rules above (including $\varnothing$ when $d(p)=0$ for Albedo). Appearance matching adds no patch-level threshold. Exact ties favor earlier frames, then smaller row-major patch indices. All current tokens in the chunk share the returned unions.

\newcounter{srretrievalalgorithm}
\newcounter{srretrievalline}
\begin{figure}[!htbp]
\centering
\begin{minipage}{\linewidth}
\refstepcounter{srretrievalalgorithm}\label{alg:history-chunk-retrieval}
\small\raggedright
\setlength{\parindent}{0pt}
\newcommand{\sralgline}[2]{
  \stepcounter{srretrievalline}\noindent
  \makebox[1.25em][r]{\scriptsize\arabic{srretrievalline}}
  \hspace*{0.7em}\hspace*{#1}#2\strut\par}
\newcommand{\sralgstage}[3][\smallskipamount]{
  \par\addvspace{#1}\noindent
  \makebox[7.7em][l]{\textbf{#2}}\emph{#3}\par\nobreak}
\newcommand{\srbest}{\mathop{\mathrm{arg\,max}}\nolimits}
\newcommand{\srmatch}{\mathop{\text{\textsc{Match}}}\nolimits}
\setcounter{srretrievalline}{0}
\hrule\smallskip
\textbf{Algorithm~\thesrretrievalalgorithm}\quad Historical patch retrieval\par
\smallskip\hrule\smallskip
\textbf{Input}\quad Reprojection and appearance evidence for $g$ and $\mathcal T_w$.\par
\textbf{Output}\quad Scene and image patch sets $(\mathcal P_g^{\mathrm S},\mathcal P_g^{\mathrm I})$.\par

\sralgstage{Frame selection}{Complementary Gain}
\sralgline{0pt}{\textbf{if} $\mathcal T_w=\varnothing$ \textbf{then return} $(\varnothing,\varnothing)$}
\sralgline{0pt}{\textbf{for} $b\in\{\mathrm S,\mathrm I\}$ \textbf{do}}
\sralgline{1em}{$\mathcal F\gets\{\srbest_{j\in\mathcal T_w}J^b(\{j\})\}$}
\sralgline{1em}{\textbf{if} $b=\mathrm S$ \textbf{and} $J^{\mathrm S}(\mathcal F)\leq0$ \textbf{then} $\mathcal F\gets\varnothing$}
\sralgline{1em}{\textbf{while} $0<|\mathcal F|<\min(N_{\mathrm{sel}},|\mathcal T_w|)$ \textbf{do}}
\sralgline{2em}{$i\gets\srbest_{j\in\mathcal T_w\setminus\mathcal F}\Delta^b(j\mid\mathcal F)$}
\sralgline{2em}{\textbf{if} $\Delta^b(i\mid\mathcal F)\leq0$ \textbf{then break}}
\sralgline{2em}{$\mathcal F\gets\mathcal F\cup\{i\}$}
\sralgline{1em}{$\mathcal F_g^b\gets\mathcal F$}

\sralgstage[\medskipamount]{Patch selection}{Argmax matching}
\sralgline{0pt}{$\mathcal F_{\mathrm{alb}}\gets\mathcal F_g^{\mathrm S}\cap\mathcal T_{\mathrm{alb}}(g)$}
\sralgline{0pt}{\textbf{for} $p\in\mathcal P_{\mathrm{cur}}(g)$ \textbf{do}}
\sralgline{1em}{$G_p\gets\srmatch_{\mathrm{geo}}(p,\mathcal F_g^{\mathrm S}\times\mathcal K)$}
\sralgline{1em}{$A_p\gets\srmatch_{\mathrm{alb}}\bigl(p,\bigcup_{i\in\mathcal F_{\mathrm{alb}}}\mathcal D_{\mathrm{alb}}(i)\bigr)$}
\sralgline{1em}{$C_p\gets\srmatch_{\mathrm{rgb}}(p,\mathcal F_g^{\mathrm I}\times\mathcal K)$}
\sralgline{0pt}{\textbf{return} $\bigl(\bigcup_p(G_p\cup A_p),\;\bigcup_p C_p\bigr)$}
\smallskip\hrule
\end{minipage}
\end{figure}

\section{\texorpdfstring{Positional Encoding and\\Attention Connectivity}{Positional Encoding and Attention Connectivity}}
\label{supp:history-interface}

We specify positional coordinates and attention connections for the history states in Sec.~\ref{supp:temporal-memory}.

\subsection{Temporal and Spatial RoPE Coordinates}
\label{supp:prefix-rope}
For branch $b$, let $\mathcal F_w^b=\bigcup_{g=1}^{12}\mathcal F_g^b$ be the frame union before patch pruning. Sort its $\ell^b$ distinct source frames chronologically as $i_j^b$, indexed from zero. With $\ell_w=\max(\ell^{\mathrm S},\ell^{\mathrm I})$, assign
\begin{equation}
\eta^b(i_j^b)=j+\ell_w-\ell^b.
\label{eq:branch-prefix-indices}
\end{equation}
The latest frame of each nonempty branch therefore occupies the slot immediately before H0. The shared slots are
\begin{equation}
\begin{aligned}
\eta_{\mathrm{H0}}&=\ell_w,\qquad \eta_{\mathrm{cond}}=\ell_w+1,\\
\eta_g&=\ell_w+2+g,\qquad g=0,\ldots,12 ,
\end{aligned}
\label{eq:prefix-temporal-indices}
\end{equation}
where $g=0$ denotes the window's first latent frame. Every retained token keeps its assigned time slot and original spatial row and column. RoPE~\maincite{su2021roformer} rotates queries and keys at these coordinates. The relative offset from current chunk $g$ to $i_j^b$ is $\ell^b+2+g-j$. This preserves the active branch's offsets when the other branch is disabled.

\subsection{Layer Connectivity and the Boundary Frame}
\label{supp:history-connectivity}
\label{supp:history-adaptation}
\label{supp:boundary-variants}
Alongside the backbone's native context, each current chunk $g\ge1$ jointly reads all history tokens selected for that chunk by the active branches (Fig.~\mainref{fig:attention-mask}). History tokens attend only to retained tokens in the same branch and current chunk, including across source frames. Only the current first-frame tokens directly read H0; image-conditioning attention remains unchanged.

H0 holds the full spatial token grid of the window's stylized first frame: paired GT during training, and at inference the initial stylized condition in the first window or the preceding window's generated endpoint thereafter.

The current stream, ordinary history, and H0 share the Q/K/V/O LoRA increments, whereas the native image-conditioning branch uses the frozen backbone projections. History uses the condition stream's timestep-zero embedding, normalization modulation, and attention and feed-forward gates.

\section{\texorpdfstring{Data Construction and\\Experimental Protocols}{Data Construction and Experimental Protocols}}
\label{supp:data-protocol}

\subsection{Paired Rendering and Available Signals}
We render source RGB and three non-photorealistic styles in Unreal Engine. Toon, Cel, and Kuwahara replay the same camera, geometry, animation, and lighting states as the source. Each rendering pipeline maintains its own temporal state and uses fixed color transforms across frames. However, even with fixed transforms, a screen-space filter can change the target appearance of a surface across viewpoints.

All sequences provide camera intrinsics, extrinsics, and camera-forward depth. For moving content, the scene-guided branch also uses Albedo and a binary mask derived from object or component IDs. The image-guided branch uses source RGB (SceneColor). Surface identities and metric geometry for annotation are kept separate from these inputs.

\subsection{Revisit and Motion Controls}
Exact repeats expose the same surface under the same view after intervening content. Offsets in position or orientation change parallax and visibility during a return. Loops, forward--backward paths, and in-place rotations cover both types of revisit. Independently controlled camera and object motion produce exits from view and occlusions. The annotations distinguish a moving surface that reappears from a static surface revealed when an occluder moves away.

\subsection{Correspondence and Visibility}
\label{supp:data-correspondence}
For static geometry, we transfer a surface point between views by camera and depth reprojection and check its historical visibility. For rigid and articulated objects, we identify the component, mesh triangle, and barycentric coordinates of the point. Rigid transforms or time-varying vertex positions transfer it to the historical time. Historical depth, camera calibration, and component identity then establish visibility.

Only confirmed visible correspondences enter evaluation. Occlusion and exits from view are distinguished from unknown cases, which include unsupported geometry. Surface IDs, meshes, deformation data, and historical visibility evidence are reserved for annotation and evaluation.

\subsection{Data Scale and Splits}
Table~\ref{tab:dataset-statistics} summarizes dataset scale. Airport, Mall, Hong Kong, and WestTown supply the training and validation pool. Removing duplicate source-window contexts gives 749 unique source training windows (2,247 stylized window configurations across three seen styles) and eight fixed training-side validation windows for monitoring convergence. We split by original capture, keeping reused segments and all their style variants together. The test set covers new trajectories in Airport and the held-out DownTown scene (433 to 1,537 frames). Its eight sequences span both scenes, static and dynamic motion, and both revisit types; all main-comparison baselines are evaluated on this same frozen test set and fixed evaluation pairs.

\begin{table}[!htbp]
\centering
\caption{Data at $960\times544$ and 30 fps. Static and dynamic columns count logical sequences before style pairing. $^{\dagger}\,$Unique source captures; $^{\ddagger}\,$logical frame occurrences.}
\label{tab:dataset-statistics}
\small
\setlength{\tabcolsep}{4pt}
\begin{tabular}{@{}lrrr@{}}
\toprule
Split & Static & Dynamic & Frames\\
\midrule
Training and validation & 43 & 9 & 32,532$^{\dagger}$\\
Test & 5 & 3 & 7,688$^{\ddagger}$\\
\bottomrule
\end{tabular}
\end{table}

\paragraph{Test sequences.}
The eight test sequences (four in Airport, four in DownTown; frame counts in parentheses) partition into the two revisit groups of Table~\mainref{tab:main-stylization}. \emph{Exact Revisit (3 static):} a double-pass rotation in Airport (P01, 769), and a forward--backward path (673) and double-lap rotation (DT rotation, 961) in DownTown. \emph{Aligned Revisit (2 static):} a two-lap lateral loop in Airport (L08, 769) and a loop with lateral offset and detour in DownTown (1,537). \emph{Aligned Revisit (3 dynamic):} moving-character reentry sequences with separate foreground and background evaluation in Airport (AP05, 1,105; AP07, 433) and DownTown (DT02, 1,441).

\subsection{Implementation and Conditioning}
\label{supp:experimental-protocol}
\label{supp:training-details}
\label{supp:transfer-evaluation}
Tables~\ref{tab:supp-training-config} and~\ref{tab:supp-inference-config} summarize the main comparison settings. Both backbones freeze the base weights and optimize shared Q/K/V/O LoRA with both retrieval branches active, using the same training split and the window-level flow-matching objective in Eq.~\maineqref{eq:flow-matching-loss}. TeleStyle (adapted) uses the same Wan2.1-T2V-1.3B LoRA training setup as StyleRecall without history retrieval. StyleRecall and StyleRecall-VACE differ in initialization and training budgets; comparison with original VACE measures adaptation and memory together.

\begin{table}[!htbp]
\centering
\captionsetup{skip=4pt}
\caption{Training configurations. GT history is used only during training.}
\label{tab:supp-training-config}
\small
\setlength{\tabcolsep}{4pt}
\renewcommand{\arraystretch}{1.0}
\begin{tabular*}{\columnwidth}{@{\extracolsep{\fill}}lll@{}}
\toprule
Setting & StyleRecall & StyleRecall-VACE\\
\midrule
Backbone & Wan2.1-T2V-1.3B & Wan2.1-VACE-14B\\
LoRA initialization & \begin{tabular}[t]{@{}l@{}}1,500 first-window\\updates\end{tabular} & \begin{tabular}[t]{@{}l@{}}New LoRA on\\official weights\end{tabular}\\
History updates & 4,000 & 2,000\\
\midrule
LoRA rank / $\alpha$ & \multicolumn{2}{l}{32 / 32}\\
Optimizer / LR & \multicolumn{2}{l}{AdamW / $10^{-4}$}\\
Effective batch & \multicolumn{2}{l}{8 stylized windows}\\
Training history & \multicolumn{2}{l}{Eligible past same-style GT frames}\\
\bottomrule
\end{tabular*}
\end{table}

\begin{table}[!htbp]
\centering
\captionsetup{skip=4pt}
\caption{Inference configurations. StyleRecall inference modes share trained weights but generate their histories independently.}
\label{tab:supp-inference-config}
\small
\setlength{\tabcolsep}{4pt}
\renewcommand{\arraystretch}{1.0}
\begin{tabular*}{\columnwidth}{@{\extracolsep{\fill}}lll@{}}
\toprule
Setting & StyleRecall & StyleRecall-VACE\\
\midrule
Sampler & UniPC & UniPC (shift 16)\\
Denoising steps & 25 & 50\\
\begin{tabular}[t]{@{}l@{}}Classifier-free\\guidance\end{tabular} & Disabled & Scale 5\\
\midrule
Window / stride & \multicolumn{2}{l}{49 / 48 frames}\\
Frames per branch & \multicolumn{2}{l}{At most 4 per current chunk}\\
History appearance & \multicolumn{2}{l}{Earlier outputs from the same run$^{*}$}\\
Next condition & \multicolumn{2}{l}{Previous generated endpoint}\\
\bottomrule
\end{tabular*}
\par\smallskip
\begin{minipage}{\columnwidth}
\footnotesize $^{*}$All reported evaluations use generated history, except for the prescribed frame~0 anchor where applicable.
\end{minipage}
\end{table}

\paragraph{Conditioning and comparison.}
Seen styles use the paired stylized frame~0 as the initial condition. For unseen styles, the frozen TeleStyle image stylizer applies a fixed style reference to source frame~0, giving 24 fixed conditions across eight sequences and three styles. Image-conditioned methods share these conditions; SANA-Streaming and EchoStyle instead use source video and fixed per-style text prompts (describing target style while preserving content and motion) via their native interfaces. CSD uses the common stylized first frame for every method and excludes generated frame~0.

\subsection{Evaluation and Resource Measurement}
\label{supp:evaluation-details}
\paragraph{Revisit evaluation.}
Frame pairs and visible correspondences are fixed across methods. For an earlier--revisit frame pair $(h,q)$, define the revisit window boundary $r(q)=48\lfloor(q-1)/48\rfloor$. Eligible evaluation pairs satisfy $h\ge1$ (excluding the initial anchor frame~0) and $r(q)-h\ge97$, separating the earlier frame from the revisit window by at least two strides. Retrieval still searches the full pool in Eq.~\eqref{eq:history-eligibility}. Each pair compares outputs from the same run. Exact Revisit uses full images at matching coordinates under matched view and scene states. Aligned Revisit bilinearly samples the earlier image in revisit coordinates on the valid visible domain in Sec.~\ref{supp:data-correspondence}.

We measure PSNR on valid pixels. For Aligned SSIM and spatial LPIPS, both images have their invalid pixels set to black before averaging the score maps at valid centers. SSIM uses RGB in $[0,1]$ and an $11\times11$ Gaussian kernel with $\sigma=1.5$. LPIPS uses AlexNet v0.1. Unconfirmed correspondences and pairs with empty support are omitted.

\paragraph{Aggregation and video metrics.}
We compute PSNR in dB per pair, average pair scores within events, and average events within each sequence. For dynamic sequences, we score moving foreground and static background separately and weight the domains equally. For Table~\mainref{tab:main-stylization}, we weight eligible sequences equally within a scene, then give equal weight to scenes and to styles within each style group. Content similarity averages cosine similarities of corresponding DINOv2 ViT-B/14 patches between source and output at $840\times476$. VBench imaging and aesthetic quality are averaged over frames. Motion smoothness uses the uninterrupted sequence.

\paragraph{Ablation quality.}
All six configurations in Table~\mainref{tab:memory-ablation} use the same 548 equally weighted Aligned Revisit samples from Toon and Kuwahara, evaluated at step~2,000 (the shared budget set by Full48's training cost). Full48, Full4, and StyleRecall were trained separately with the same source-based frame selection strategy. Full48 allows each chunk to read 48 full historical frames, Full4 restricts each chunk to at most four full frames per branch, and StyleRecall retains matched patches within the same selections as Full4. S-only, I-only, and No history reuse the step-2,000 StyleRecall checkpoint; No history disables H0 as well as ordinary history while retaining the native boundary-image condition.

\paragraph{DiT cost.}
The H200 benchmark uses a dedicated three-sequence timing subset in Toon and Kuwahara: an additional Airport yaw sequence (625 frames, 12 noninitial windows) together with AP07 (433 frames, 8) and DT rotation (961 frames, 19), totaling 78 noninitial 49-frame windows per configuration. Each configuration uses its step-2,000 checkpoint, batch size one, and FP16 DiT execution. After one untimed forward per window, we sum the synchronized times for 25 denoising forwards. FLOPs and time are averaged across windows. Memory is the largest per-window peak of allocated GPU memory with the VAE offloaded. The interval covers the DiT forward passes. Retrieval, history encoding, and scheduling fall outside it. We count two FLOPs per multiply--accumulate in matrix multiplications, convolutions, and attention QK and AV products using recorded operator shapes.

\newpage
\section{Additional Revisit Results}
\label{supp:additional-results}

\subsection{Failure Cases}
\label{supp:failure-cases}
Figure~\ref{fig:supp-failure-cases} contrasts two limitations of StyleRecall (S+I).

\smallskip\noindent\textbf{Ambiguous Albedo matching.}
In DT02, the scene-guided branch's Albedo cue matches a query patch on the left side of a symmetric harness and shirt pattern (F557) to the opposite side (F281, cosine 0.932) rather than the corresponding left-side reference (0.889). Without deformable 3D tracking, symmetric or repetitive garment textures can still admit mismatched local patches into the shared reference set.

\smallskip\noindent\textbf{Artifacts in generated history.}
In P01 (Anime), identical source views provide a correct correspondence, yet the earlier output's malformed letters persist on revisit, showing that accurate retrieval does not automatically correct existing generation artifacts.

\par\medskip
{
\noindent\begin{minipage}{\columnwidth}
\centering
\includegraphics[width=\columnwidth]{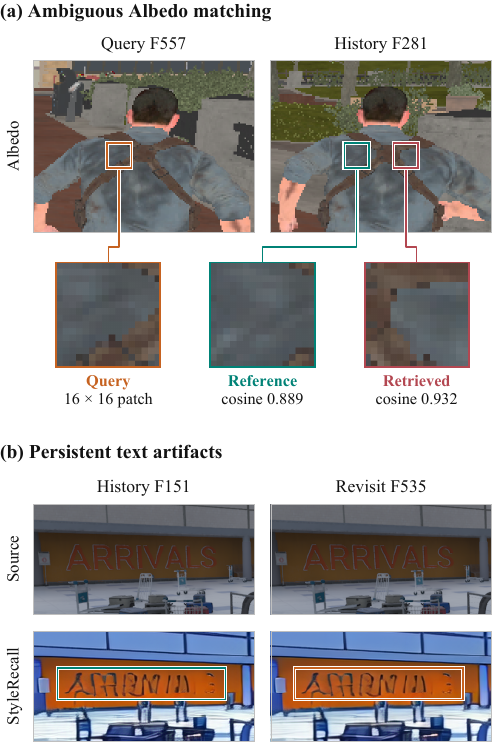}
\captionsetup{hypcap=false}\captionof{figure}{\textbf{Failure cases of StyleRecall (S+I).} (a) Unified-viewpoint Albedo crops and enlarged $16\times16$ patches compare the query (orange), the corresponding reference (teal, from DT02 correspondence annotations), and the retrieved match on the opposite strap (red), which scores higher despite differing surface correspondence. (b) Malformed generated text recurs despite identical source views; boxes highlight the artifacts. Frame indices are zero-based.}
\label{fig:supp-failure-cases}
\end{minipage}\par}

\clearpage
\twocolumn[{
\subsection{Additional 3DGS Visualizations}
\label{supp:3dgs-visualizations}
Figures~\ref{fig:supp-3dgs-exact} and~\ref{fig:supp-3dgs-aligned} extend Fig.~\mainref{fig:3dgs-application} with eight sequences from six static scenes in SpatialVerse's \href{https://huggingface.co/datasets/spatialverse/InteriorGS}{InteriorGS}, using the released 3DGS models reconstructed from renderings of artist-designed environments. We render loop, out-and-back, and in-place rotation trajectories, and apply the UE-trained TeleStyle-based StyleRecall (S+I) without further adaptation in Anime, Watercolor, Flat Vector, and an additional unseen Comic style (Fig.~\ref{fig:supp-3dgs-aligned}(a) expands Fig.~\mainref{fig:3dgs-application}(b), and Fig.~\ref{fig:supp-3dgs-exact}(d) shows the Comic counterpart of Fig.~\mainref{fig:3dgs-application}(a)).

Retrieval uses source RGB, cameras, and rendered 3DGS depth (converted to centimeters under Sec.~\ref{supp:geometric-support}). Aligned evaluation uses the dataset-provided \href{https://huggingface.co/datasets/spatialverse/SAGE-3D_Collision_Mesh}{SAGE-3D Collision Mesh} as approximate evaluation geometry.

\par\medskip\begin{minipage}{\textwidth}
\centering
\includegraphics[width=\textwidth]{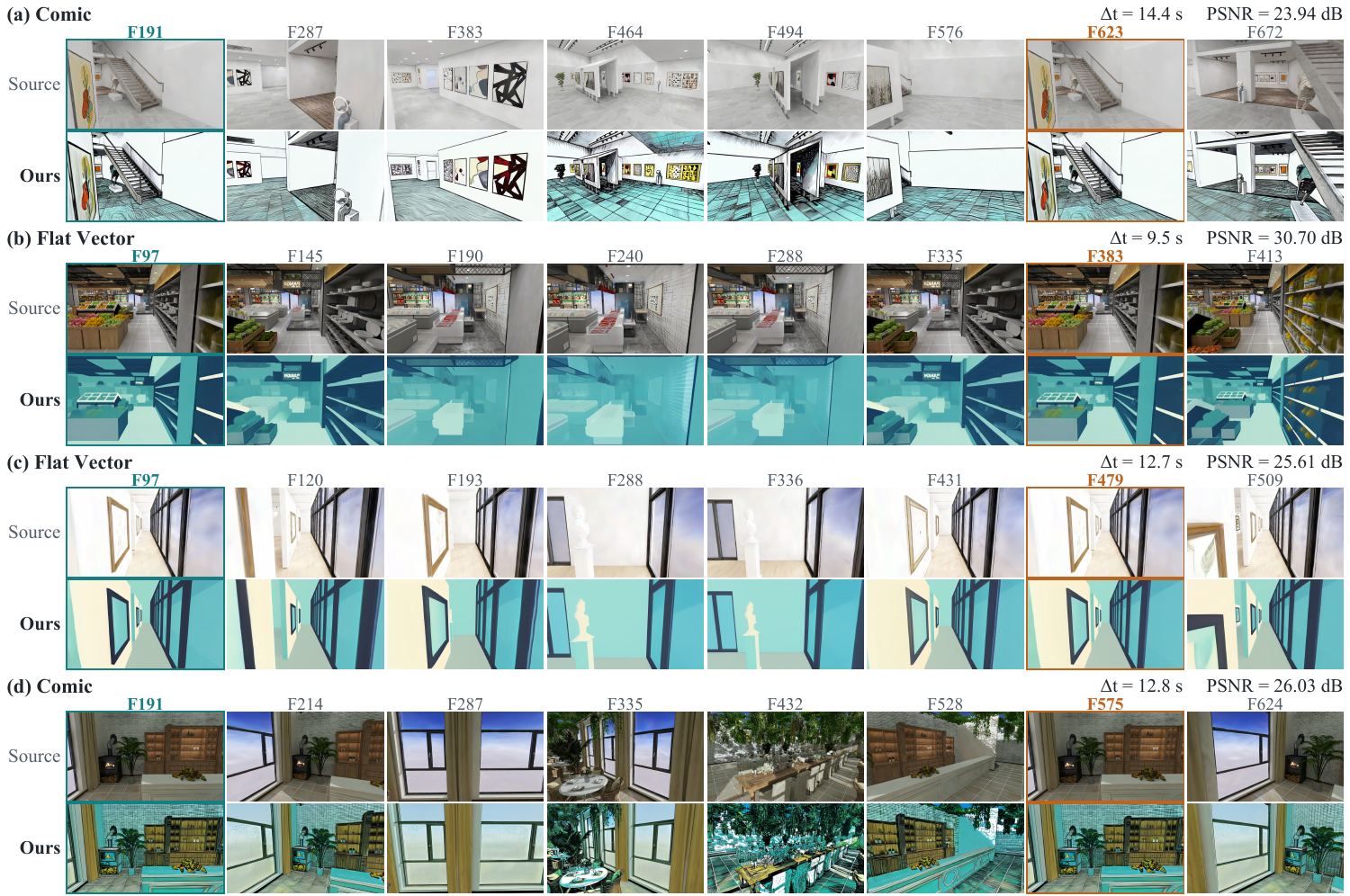}
\captionsetup{hypcap=false}\captionof{figure}{\textbf{Exact revisits in reconstructed 3DGS scenes.} Source frames (top) and StyleRecall (S+I) outputs (bottom) follow the camera trajectory. Teal and orange mark the evaluated earlier and revisited frames; F is the frame index and $\Delta t$ their time gap. PSNR compares outputs from the same run at matching viewpoints.}
\label{fig:supp-3dgs-exact}
\end{minipage}\par\medskip}]

\clearpage
\twocolumn[{
\begin{minipage}{\textwidth}
\centering
\includegraphics[width=\textwidth]{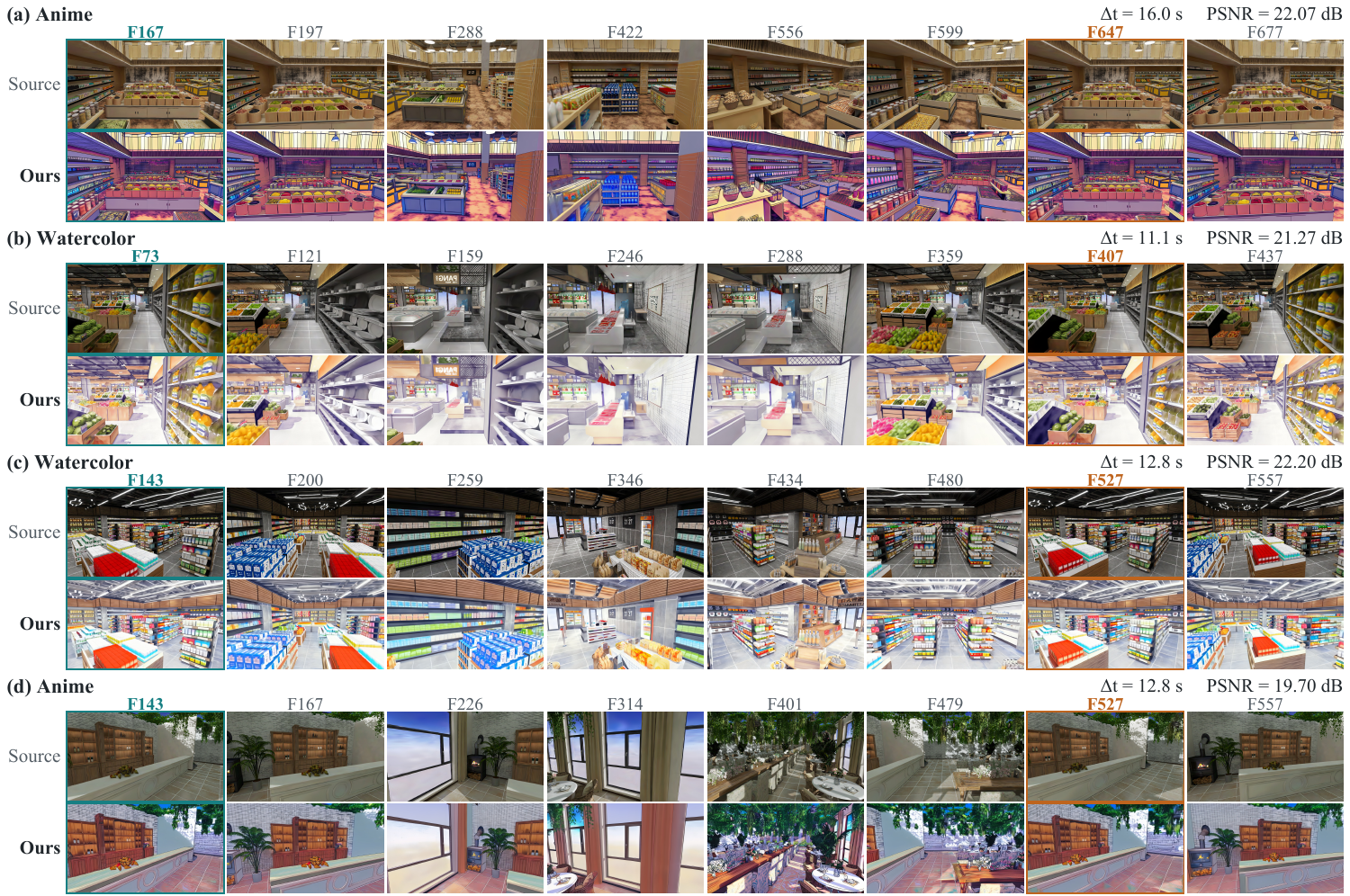}
\captionsetup{hypcap=false}\captionof{figure}{\textbf{Aligned revisits in reconstructed 3DGS scenes.} Layout and color coding follow Fig.~\ref{fig:supp-3dgs-exact}. PSNR compares outputs from the same run after bilinear alignment on the valid visible domain determined by the collision meshes.}
\label{fig:supp-3dgs-aligned}
\end{minipage}\par\medskip}]

\clearpage
\onecolumn

\subsection{Continuous UE Comparisons}
\label{app:ue-continuous}
Figures~\ref{fig:supp-ue-static-continuous} and~\ref{fig:supp-ue-dynamic-continuous} expand Figs.~\mainref{fig:exact-revisit}(b), \mainref{fig:aligned-revisit}(b), and~\mainref{fig:aligned-revisit}(c) into continuous timelines across all baselines. Image-conditioned methods share the displayed first-frame condition; SANA-Streaming and EchoStyle use fixed text prompts (Sec.~\ref{supp:experimental-protocol}) and exhibit cumulative exposure or color drift over long rollouts.
\par\smallskip
\begin{minipage}{\textwidth}
\centering
\includegraphics[width=.91\textwidth]{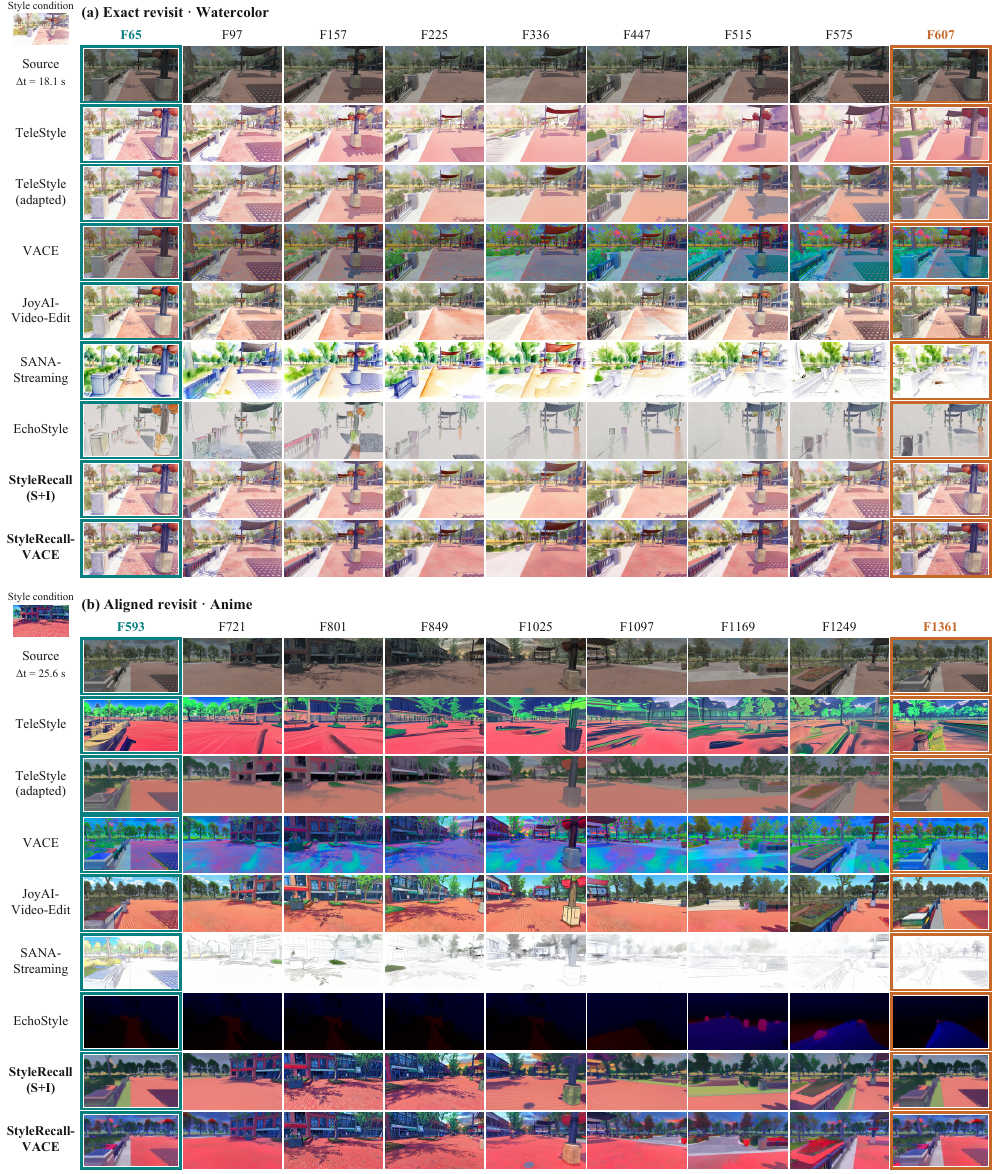}
\captionsetup{hypcap=false}\captionof{figure}{\textbf{Continuous comparisons on static UE sequences.} Selected frames show an exact revisit in Watercolor and an aligned revisit in Anime. Teal and orange borders mark the earlier and revisited observations, enabling comparison of each method's own appearance consistency over time.}
\label{fig:supp-ue-static-continuous}
\end{minipage}\par\medskip

\clearpage
\begin{minipage}{\textwidth}
\centering
\includegraphics[width=.96\textwidth]{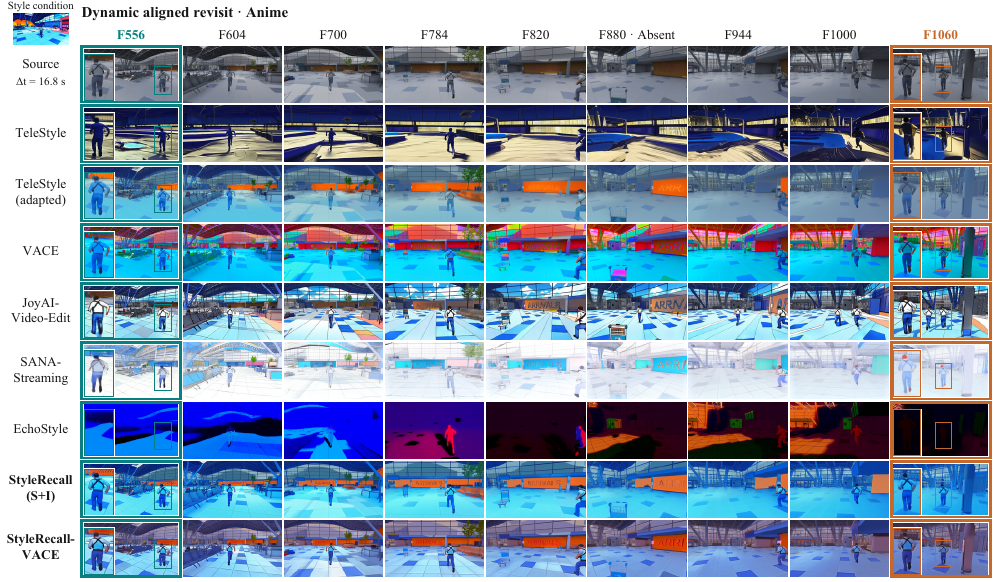}
\captionsetup{hypcap=false}\captionof{figure}{\textbf{Continuous comparison under dynamic reappearance.} The same person leaves the view and later returns. Teal and orange borders mark the earlier and revisited observations; insets highlight changes in the person's appearance.}
\label{fig:supp-ue-dynamic-continuous}
\end{minipage}\par\medskip

\clearpage
\subsection{Retrieval Branch Ablation}
\label{app:retrieval-branch-ablation}
Figure~\ref{fig:supp-retrieval-branches} complements the quantitative ablations with static and dynamic revisit examples.
\par\smallskip
\begin{minipage}{\textwidth}
\centering
\includegraphics[width=0.81\textwidth]{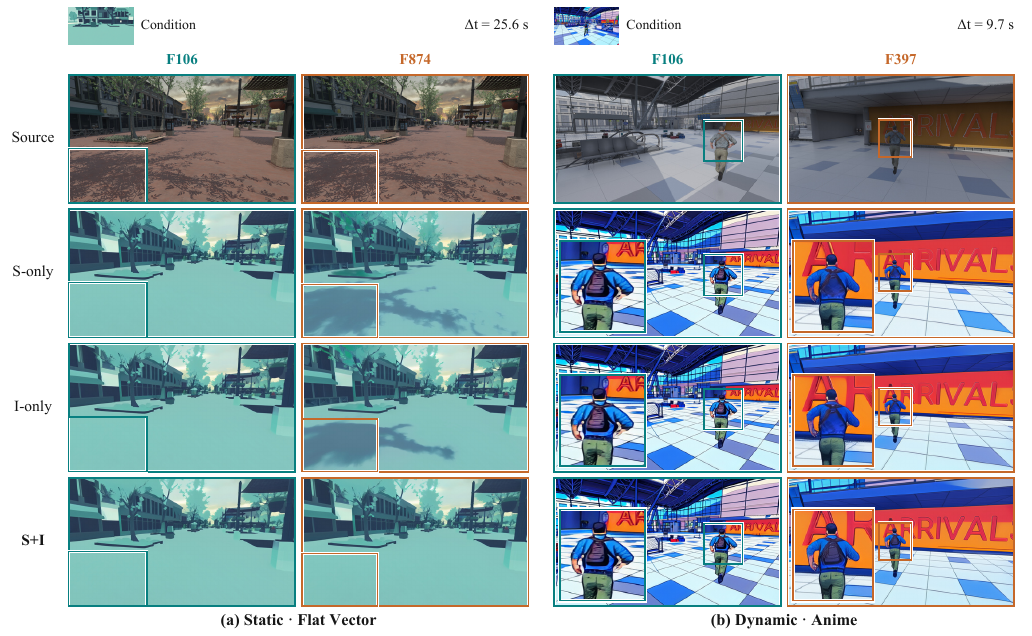}
\captionsetup{hypcap=false}\captionof{figure}{\textbf{Qualitative ablation of retrieval branches.} We compare scene-guided (S), image-guided (I), and joint (S+I) retrieval using the same trained model. Each mode is compared with its own earlier output (teal) at the revisit (orange). Boxes highlight better preservation of ground shading in (a) and character backpack and clothing details in (b) with joint retrieval.}
\label{fig:supp-retrieval-branches}
\end{minipage}\par\medskip

\subsection{Real Retrieval and Compact References}
\label{app:real-retrieval}
Figure~\ref{fig:supp-real-retrieval} shows an AP07/Anime example of Algorithm~\ref{alg:history-chunk-retrieval}, using history from the same generation run.
\par\smallskip
\begin{minipage}{\textwidth}
\centering
\includegraphics[width=0.81\textwidth]{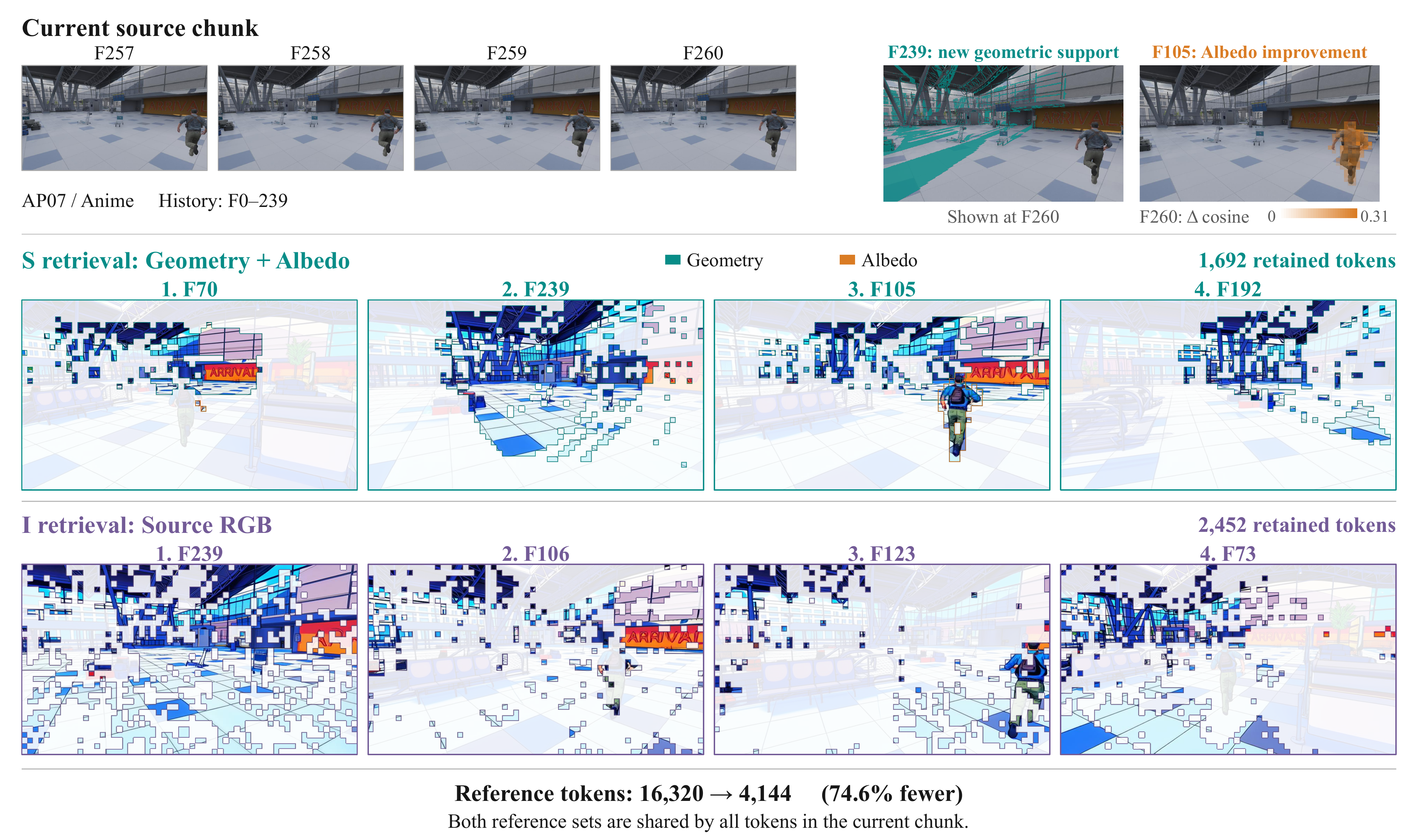}
\captionsetup{hypcap=false}\captionof{figure}{\textbf{Real retrieval and compact history references.} Columns follow selection order; unfaded patches form each branch's reference set, shared by the current chunk. At F260, F239 adds geometric support and F105 improves Albedo matching over earlier selections. The two sets retain 4,144 of 16,320 full-frame reference tokens (74.6\% fewer), excluding H0.}
\label{fig:supp-real-retrieval}
\end{minipage}\par\medskip

\end{document}